\documentclass[juq,onefignum,onetabnum,onealgnum]{siamonline250211}

\usepackage{amsfonts,amssymb,bm}
\usepackage{mathtools}
\mathtoolsset{centercolon}
\usepackage{xcolor}
\usepackage{algorithmic}
\usepackage[final]{microtype}
\usepackage{booktabs}

\ifdefined\assumption\else
  \newsiamthm{assumption}{Assumption}
\fi
\ifdefined\remark\else
  \newsiamremark{remark}{Remark}
\fi
\ifdefined\claim\else
  \newsiamthm{claim}{Claim}
\fi

\newcommand{\mcH}{\mathcal{H}}
\newcommand{\mcX}{\mathcal{X}}
\newcommand{\mcE}{\mathcal{E}}
\providecommand{\mathbbm}{\mathbb}
\newcommand{\R}{\mathbbm{R}}
\newcommand{\E}{\mathbbm{E}}
\newcommand{\norm}[1]{\ensuremath{\left\lVert #1 \right\rVert}}
\newcommand{\iid}{\stackrel{\mathrm{i.i.d.}}{\sim}}
\providecommand{\argmax}{\operatorname*{arg\,max}}
\providecommand{\argmin}{\operatorname*{arg\,min}}

\title{Anchored Nystr\"om Gaussian Process Surrogates in the Noiseless Regime}
\author{Hwanwoo Kim\thanks{Department of Mathematical Sciences,
The University of Texas at Dallas, Richardson, TX, USA
(\email{hwanwoo.kim@utdallas.edu}).}
\and Daniel Sanz-Alonso\thanks{Department of Statistics,
University of Chicago, Chicago, IL, USA
(\email{sanzalonso@uchicago.edu}, \email{syy@uchicago.edu}).}
\and Stephen Yin\footnotemark[2]}

\headers{Anchored Nystr\"om Surrogates}{H. Kim, D. Sanz-Alonso, and S. Yin}

\begin{document}

\maketitle

\begin{abstract}
Gaussian processes (GPs) are widely used for surrogate modeling, but exact GP conditioning becomes computationally prohibitive as the number of function evaluations grows. We introduce an anchored Nystr\"om surrogate for the noiseless regime based on a subset of the evaluation points, called inducing points. The surrogate uses all available function evaluations but lies in a low-dimensional space spanned by kernel translates centered at the inducing points. An anchor penalty regularizes the fit toward the kernel interpolant on the inducing points. Without anchoring, the construction reduces to the standard noiseless Nystr\"om surrogate. In the limit of strong anchoring, it recovers the GP surrogate conditioned only on evaluations at the inducing points. We establish deterministic uniform approximation bounds for the anchored surrogate. By incorporating random exploration into the selection of inducing points, we obtain high-probability convergence rates even when the number of inducing points grows sublinearly with the total number of function evaluations. We then investigate the use of anchored Nystr\"om surrogates in Bayesian optimization and Bayesian inference. For the former, we establish simple regret bounds. For the latter, we construct surrogates for the unnormalized log-posterior density and derive convergence rates in Hellinger distance between the resulting approximate and exact posterior distributions. Numerical experiments illustrate the role of anchoring and compare the accuracy and computational cost of the different surrogates.
\end{abstract}



\section{Introduction}
\label{sec:introduction}
Many problems in optimization and Bayesian inference require
repeated evaluations of computationally expensive functions.
Gaussian process (GP) surrogates provide a flexible framework
for approximating such functions from a limited number of
evaluations \cite{rasmussen2005gaussian,stein2012interpolation}.
Unlike in many statistical regression problems, in surrogate
modeling one often has access to \emph{noiseless} function evaluations.
This is particularly natural in optimization and Bayesian
inference, where objective functions and likelihoods are
often evaluated using deterministic numerical solvers.
In the noiseless regime, the construction and analysis of
GP surrogates are closely connected to the classical theory
of kernel interpolation and scattered data approximation
\cite{wendland2004scattered,kanagawa2018gaussian}.

A well-known limitation of GP surrogate modeling is that its 
computational cost grows rapidly with the number of function 
evaluations. Indeed, conditioning a GP on $n$ observations 
requires, in general, $O(n^3)$ operations and $O(n^2)$ memory, 
while evaluating the resulting surrogate at a new location 
requires $n$ kernel evaluations. These costs become particularly 
burdensome in Bayesian optimization, where the surrogate is 
sequentially updated, and in Bayesian inference, where the 
surrogate is repeatedly evaluated to approximate posterior 
expectations. Our aim in this paper is to develop scalable 
GP surrogates in the noiseless regime with provable 
approximation guarantees.

Numerous approaches have been proposed to enhance the 
scalability of GP methodology 
\cite{vecchia1988estimation, katzfuss2022scaled, rahimi2007random, lazaro2010sparse, williams2001using, quinonero2005unifying,liu2019gaussianprocessmeetsbig}. 
Here, we consider approaches that restrict the surrogate 
to a low-dimensional space spanned by kernel translates 
centered at $m$ inducing points selected from the $n$ 
evaluation points, with $m\ll n$. 
A simple approach is to discard the remaining $n-m$
observations and construct a GP surrogate conditioned
only on evaluations at the inducing points.
We call the resulting surrogate the subset GP surrogate.
This approach is particularly natural in the noiseless
regime, where classical results from scattered data
approximation provide error bounds for kernel
interpolants.
An alternative, pursued by Nystr\"om methods, is to
leverage all $n$ observations in determining the
coefficients of the $m$ kernel translates. 
The latter approach raises the question of how to 
use all available function evaluations while 
retaining the approximation guarantees of kernel 
interpolation.

Motivated by this question, we introduce an anchored
Nystr\"om surrogate that penalizes deviations from
the kernel interpolant on the inducing points.
The anchor penalty stabilizes the full-data fit and
allows us to establish uniform approximation bounds
in terms of the power function associated with the
inducing point set.
Our construction recovers the standard noiseless
Nystr\"om surrogate in the absence of anchoring and
the subset GP surrogate in the limit of strong anchoring.
As with standard Nystr\"om methods, the computational
cost of constructing the anchored surrogate is
$O(nm^2)$ for fixed input dimension.

Our theoretical analysis builds on \cite{kim2025enhancing},
where random exploration was used to enhance the accuracy
of GP surrogates in Bayesian optimization.
Here, we leverage random exploration to ensure that the
inducing points provide good coverage of the domain.
Combined with anchoring, this approach yields provably
convergent surrogates even when the number of inducing
points grows sublinearly with the number of function
evaluations.
We further investigate the implications of uniform
surrogate approximation for Bayesian optimization
and posterior approximation in Bayesian inference.

\subsection{Main contributions}

Our main contributions are as follows. \vspace{0.25cm}

\begin{itemize}

    \item \textbf{Surrogate modeling.}
    We introduce the anchored Nystr\"om surrogate, which
    recovers the standard noiseless Nystr\"om surrogate
    and the subset GP surrogate as limiting cases
    (Section~\ref{sec:anchored-nystrom-surrogate}).
    We establish a deterministic uniform approximation bound
in Theorem~\ref{thm:anchored-nystrom-approximation}.
Theorem~\ref{thm:anchored-random-nystrom-rate} provides
high-probability convergence rates even when the number
of inducing points grows sublinearly with the number
of function evaluations. \vspace{0.25cm}

    \item \textbf{Bayesian optimization.}
    We incorporate anchored Nystr\"om surrogates into the
    EXPLOIT+ algorithm introduced in \cite{kim2025enhancing}
    (Section~\ref{sec:bayesian-optimization-algorithm}).
    Theorem~\ref{thm:anchored-random-nystrom-regret}
    establishes simple regret bounds that quantify the
    dependence of the convergence rate on the dimension
    of the surrogate space. \vspace{0.25cm}

    \item \textbf{Posterior approximation.}
    We use anchored Nystr\"om surrogates for the
    unnormalized log-posterior density to facilitate
    Bayesian inference
    (Section~\ref{sec:posterior-approximation-with-anchored-nystrom-surrogates}).
    Building on a stability result for surrogate-based
    posterior distributions,
    Theorem~\ref{thm:posterior-rate-for-anchored-nystrom-surrogates}
    establishes convergence rates in Hellinger distance. \vspace{0.25cm}
 
    \item \textbf{Numerical experiments.}
    We complement our theoretical analysis with numerical
    experiments in surrogate modeling, Bayesian optimization,
    and posterior approximation (Section \ref{sec:numerical-experiments}).
    Our experiments investigate the role of anchoring
    and compare the accuracy and computational cost
    of anchored Nystr\"om surrogates with those of
    standard noiseless Nystr\"om and subset GP surrogates.
\end{itemize}

\subsection{Related work}

\paragraph{Scalable Gaussian processes}
The computational challenges associated with GP 
methodology in large-data regimes have motivated 
a substantial body of work; see 
\cite{liu2020gaussian} for a review. 
Our approach is most closely related to low-rank 
kernel approximations based on the Nystr\"om method 
\cite{williams2001using,rudi2016lessismore} and to 
inducing point approximations of GPs 
\cite{quinonero2005unifying,snelson2006sparse,titsias2009variational}. 
Connections between these two families of methods 
were investigated in 
\cite{wild2023connectionsequivalencesnystrommethod}, 
where the authors provided a reproducing kernel 
Hilbert space interpretation of sparse variational 
GP approximations. Recent theoretical analyses of sparse kernel methods 
include \cite{rudi2016lessismore}, where optimal 
learning rates were established under suitable 
choices of the number of inducing points, and 
\cite{vakili2022improvedconvergenceratessparse}, 
where confidence bounds for sparse kernel methods 
were used to derive guarantees for regression and 
optimization. Our focus is on the noiseless regime and on the 
uniform approximation of the underlying function, 
rather than on approximating the GP posterior 
conditioned on all observations.

\paragraph{Bayesian optimization}
Much of the theoretical literature on Bayesian 
optimization has focused on algorithms that rely 
on GP uncertainty estimates to balance exploration 
and exploitation \cite{srinivas2010gaussian,chowdhury2017kernelized, takeno2025regret, iwazaki2025improved}. 
The convergence of optimization algorithms based on 
GP surrogates in the noiseless regime was investigated 
in \cite{bull2011convergence, iwazaki2026gaussian, vazquez2026simple}. Of particular interest to us is \cite{kim2025enhancing}, which demonstrated 
that supplementing surrogate-based acquisition 
strategies with random exploration steps leads to 
improved convergence guarantees in the noiseless 
regime. Our work builds on the EXPLOIT+ algorithm introduced 
there, which does not require uncertainty estimates 
from the surrogate. While \cite{kim2025enhancing} considered GP surrogates 
conditioned on all previous function evaluations, 
our focus here is on the construction and analysis 
of surrogates whose dimension is substantially smaller 
than the number of function evaluations.

\paragraph{Surrogate-based Bayesian inference}
The use of GP surrogate models to facilitate Bayesian inference with expensive-to-evaluate likelihoods has been investigated in, among others, 
\cite{stuart2018posterior,cleary2021calibrate, jarvenpaa2021parallel,helin2022introduction, matsubara2025sampling, roberts2026propagating}. 
The theoretical justification of these approaches often relies on stability results that translate approximation bounds for the likelihood or the forward model into approximation bounds for the posterior distribution. In addition, the choice of evaluation points plays an important role in the accuracy of the resulting posterior approximation \cite{helin2022introduction,kim2025enhancing}. 
Here, we investigate how to exploit all available function evaluations while keeping the dimension of the surrogate space substantially smaller than the number of evaluations. Combining our uniform approximation bounds with posterior stability results, we establish convergence rates in Hellinger distance even when the number of inducing points grows sublinearly with the number of function evaluations.

\subsection{Outline}

Section~\ref{sec:background} formalizes our problem 
setting and provides necessary background on GP 
surrogate modeling, Bayesian optimization, and 
surrogate-based Bayesian inference. 
In Section~\ref{sec:scalable-kernel-based-surrogates-with-random-exploration}, 
we introduce the anchored Nystr\"om surrogate and 
discuss its use in conjunction with acquisition 
strategies with random exploration. 
Our main theoretical results are established in 
Section~\ref{sec:theoretical-guarantees}, 
and complementary numerical experiments are presented 
in Section~\ref{sec:numerical-experiments}. 
We close in Section~\ref{sec:discussion} with a 
discussion of our findings and directions for future 
research. 
Most proofs are deferred to Appendix~\ref{app:proofs}.

\section{Surrogate modeling for optimization and Bayesian inference}
\label{sec:background}
In this section, we introduce the surrogate modeling framework
and the two downstream tasks that motivate our analysis.
Section~\ref{sec:surrogate-modeling-for-noiseless-blackbox-objectives}
reviews GP surrogate modeling in the noiseless regime.
Sections~\ref{sec:bayesian-optimization-objective}
and \ref{sec:posterior-approximation-objective} describe
Bayesian optimization and surrogate-based posterior approximation,
respectively, emphasizing their connection to uniform surrogate
accuracy. Finally, Section~\ref{sec:unified-scalable-surrogates}
reviews an acquisition strategy with random exploration that
supports both tasks.

\subsection{Gaussian process surrogates}
\label{sec:surrogate-modeling-for-noiseless-blackbox-objectives}

Let $\mcX\subset\R^d$ be a compact domain, and consider a 
deterministic black-box function $f:\mcX\to\R$ whose 
evaluation is computationally expensive. We seek to 
approximate $f$ from noiseless function evaluations.
We are primarily motivated by applications where $f$ 
represents an objective function to be maximized or the 
logarithm of an unnormalized posterior density.

To construct a surrogate for $f$, we model it using
a zero-mean GP prior $f\sim\mathcal{GP}(0,k)$, where
$k:\mcX\times\mcX\to\R$ is a continuous, symmetric
positive-definite covariance kernel.
Given
$
    X_n = \{ x_i \}_{i=1}^{n},
$
let
$
    F_n = [f(x_1),\ldots,f(x_{n})]^\top,~
    k_{X_n}(\cdot) = [k(\cdot,x_1),\ldots,k(\cdot,x_{n})]^\top, 
$
with the kernel matrix
$K_{X_n, X_n} = [k(x_i,x_j)]_{i,j=1}^{n}$.
Assuming that $K_{X_n, X_n}$ is invertible, conditioning the GP prior on $X_n, F_n$ yields the posterior mean, covariance, and standard deviation
\begin{alignat}{2}
    \mu_{X_n,F_n}(x)
    &= k_{X_n}^\top(x) K_{X_n,X_n}^{-1} F_n,
    &\qquad x &\in \mcX,
    \label{eq:gp_posterior_mean}\\
    \sigma^2_{X_n}(x,x')
    &= k(x,x') - k_{X_n}^\top(x)
    K_{X_n,X_n}^{-1} k_{X_n}(x'),
    &\qquad x,x' &\in \mcX,
    \label{eq:gp_posterior_covariance}\\
    \sigma_{X_n}(x)
    &= \sqrt{\sigma^2_{X_n}(x,x)},
    &\qquad x &\in \mcX.
    \label{eq:gp_posterior_std}
\end{alignat}
We use the posterior mean as a surrogate for $f$ and 
write $\mu_n\coloneqq\mu_{X_n,F_n}$ when the dependence 
on $X_n$ and $F_n$ is clear from the context.
Note that $\mu_n$ is a linear combination of the $n$ 
kernel translates $k(\cdot,x_i)$ and interpolates 
the function values at $X_n$.
In Section~\ref{sec:anchored-nystrom-surrogate}, we develop
surrogates represented by only $m\ll n$ kernel translates
while incorporating all $n$ function evaluations.

The choice of covariance kernel $k$ determines the 
regularity and approximation properties of the surrogate. Two commonly used choices are the squared-exponential (SE) kernel
\begin{equation*}
    k_{\mathrm{SE}}(x,x')
    =\exp\left(
        -\frac{\|x-x'\|_2^2}{2\ell^2}
    \right),
\end{equation*}
and the Mat\'ern kernel
\begin{equation*}
    k_{\mathrm{Mat}}(x,x')
    =\frac{2^{1-\nu}}{\Gamma(\nu)}
    \left(
        \frac{\sqrt{2\nu}\|x-x'\|_2}{\ell}
    \right)^\nu
    K_\nu\left(
        \frac{\sqrt{2\nu}\|x-x'\|_2}{\ell}
    \right),
\end{equation*}
where $\ell>0$ is a length-scale parameter, $\nu>0$ controls smoothness, and $K_\nu$ is the modified Bessel function of the second kind. 
Both kernels are normalized to have unit marginal variance
and can be scaled by a positive variance parameter.
The SE kernel models highly smooth functions, whereas the Mat\'ern kernel accommodates different degrees of smoothness through $\nu$, approaching the SE kernel as $\nu\to\infty$ \cite{stein2012interpolation}.

\subsection{Bayesian optimization}
\label{sec:bayesian-optimization-objective}

In black-box optimization, the goal is to identify a global 
maximizer of $f$,
\begin{equation*}
    x^\star\in\argmax_{x\in\mcX} f(x).
\end{equation*}
Bayesian optimization (BO) algorithms use surrogate models 
to guide the sequential evaluation of $f$.
Let $n_t$ denote the number of distinct evaluation points
collected after $t$ iterations, and write
$X_t\coloneqq X_{n_t}$ when the distinction is clear
from the context.
At iteration $t$, a generic BO strategy selects an 
evaluation point
\begin{equation*}
    x_t\in\argmax_{x\in\mcX}\operatorname{Acq}_{t-1}(x),
\end{equation*}
where $\operatorname{Acq}_{t-1}:\mcX\to\R$ is an 
acquisition function constructed from the current surrogate.
The function $f$ is then evaluated at $x_t$, and the 
surrogate is updated using the new evaluation.

GPs are among the most widely used surrogate models in BO,
with common acquisition strategies including expected 
improvement \cite{mockus1978application,jones1998efficient}, upper confidence 
bound \cite{srinivas2010gaussian}, and Thompson sampling 
\cite{russo2014learning, chowdhury2017kernelized}. These strategies leverage
GP posterior uncertainty to balance exploration and 
exploitation. In this paper, we focus on an alternative
strategy that combines surrogate maximization with random
exploration (Section~\ref{sec:unified-scalable-surrogates}).

The performance of BO algorithms is commonly measured 
by the simple regret
\begin{equation}
    S_t = f(x^\star) - \max_{x\in X_t} f(x),
    \label{eq:simple_regret}
\end{equation}
which quantifies the gap between the global maximum and 
the best objective value observed after $t$ iterations.
For acquisition strategies based on surrogate maximization,
uniform approximation bounds translate directly into simple
regret bounds. We exploit this connection in our analysis
of anchored Nystr\"om surrogates for Bayesian optimization.

\subsection{Posterior approximation}
\label{sec:posterior-approximation-objective}

GP surrogates can also facilitate Bayesian inference when
likelihood evaluations are computationally expensive
\cite{cleary2021calibrate,stuart2018posterior,
helin2022introduction,kim2025enhancing}.
Suppose that $f$ denotes the logarithm of an unnormalized
posterior density, given by the sum of the log-likelihood
and the log-prior. The corresponding posterior density is
\begin{equation}
    \pi(x)=\frac{\exp(f(x))}{Z_\pi},
    \qquad
    Z_\pi=\int_{\mcX}\exp(f(x))\,dx,
    \label{eq:true_posterior}
\end{equation}
where $Z_\pi$ is the normalizing constant.
Note that the data are fixed when evaluating $f$.
Thus, our assumption of noiseless function evaluations
does not preclude noise in the statistical model for
the data.
When evaluations of $f$ are expensive, conventional
posterior inference methods, such as Markov chain Monte
Carlo (MCMC), may be computationally prohibitive.

A surrogate-based alternative replaces $f$ with the GP
posterior mean $\mu_n$, yielding the approximate posterior
density
\begin{equation}
    \pi_n(x)=\frac{\exp(\mu_n(x))}{Z_{\pi_n}},
    \qquad
    Z_{\pi_n}=\int_{\mcX}\exp(\mu_n(x))\,dx.
    \label{eq:approx_posterior}
\end{equation}
When $\mu_n$ is substantially cheaper to evaluate than $f$,
the resulting approximation facilitates posterior sampling
and the estimation of posterior expectations.

We measure the accuracy of the posterior approximation
in Hellinger distance, defined by
\begin{equation}
    d_H^2(\pi,\pi_n)
    \coloneqq
    \frac{1}{2}\int_{\mcX}
    \left(\sqrt{\pi(x)}-\sqrt{\pi_n(x)}\right)^2\,dx.
    \label{eq:hellinger-distance}
\end{equation}
Unlike optimization, which seeks to identify a global
maximizer of $f$, posterior approximation requires
capturing the distribution of probability mass across
$\mcX$. Uniform approximation bounds for $f$ translate
into bounds on the Hellinger distance between $\pi$ and
$\pi_n$. We exploit this connection in our analysis of
anchored Nystr\"om surrogates for Bayesian inference. 

\subsection{Acquisition with random exploration}
\label{sec:unified-scalable-surrogates}

One strategy that facilitates both optimization and posterior
approximation is EXPLOIT+ \cite{kim2025enhancing}, which
combines surrogate maximization with random exploration.
Write $\mu_t\coloneqq\mu_{X_{n_t},F_{n_t}}$ for the GP
posterior mean constructed from the evaluations collected
after $t$ iterations.
Following an initial design, at each iteration $t$,
EXPLOIT+ selects two evaluation points:
\begin{equation}
\begin{aligned}
    x_t
    &\in \argmax_{x\in\mcX} \mu_{t-1}(x),\\
    \tilde{x}_t
    &\sim Q,
\end{aligned}
\label{eq:exploit_plus}
\end{equation}
where $Q$ is a probability distribution on $\mcX$ with a strictly positive density, typically
the uniform distribution, and the random exploration points
are drawn independently from $Q$.
The point $x_t$ exploits the current surrogate to identify
promising regions of the domain, while $\tilde{x}_t$
promotes global coverage of the domain.
Both points are evaluated and the dataset is updated as
$X_t=X_{t-1}\cup\{x_t,\tilde{x}_t\}$.

After $T$ iterations, for optimization, the best observed point
\begin{equation}
    \widehat{x}_T\in\argmax_{x\in X_T} f(x)
    \label{eq:exploit_plus_recommendation}
\end{equation}
serves as an approximation to a global maximizer $x^\star$.
For Bayesian inference, the final surrogate $\mu_T$ is used
to construct an approximate posterior density as described
in Section~\ref{sec:posterior-approximation-objective}.
Under suitable regularity assumptions, the random exploration
component of EXPLOIT+ yields near-optimal space-filling rates.
Building on this property, the paper \cite{kim2025enhancing} established
near-optimal decay rates for simple regret and convergence
guarantees for posterior approximation in Hellinger distance.

Two features of EXPLOIT+ are particularly relevant to our
work. First, the acquisition strategy does not require
surrogate uncertainty estimates, facilitating the use of
alternative surrogate constructions. 
Second, random exploration provides a mechanism for
selecting inducing points with good space-filling
properties.
We exploit these two features in the construction and
analysis of scalable surrogates based on anchored
Nystr\"om approximations.

\section{Scalable Gaussian process surrogates with random exploration}
\label{sec:scalable-kernel-based-surrogates-with-random-exploration}
This section develops scalable GP surrogates for
optimization and Bayesian inference.
Section~\ref{sec:anchored-nystrom-surrogate} introduces
the anchored Nystr\"om surrogate and discusses its
interpretation, limiting cases, and computational cost.
Section~\ref{sec:bayesian-optimization-algorithm}
incorporates anchored Nystr\"om surrogates into the
EXPLOIT+ algorithm for Bayesian optimization.
Finally,
Section~\ref{sec:posterior-approximation-with-anchored-nystrom-surrogates}
describes how the same algorithm can be used for posterior
approximation.

\subsection{Anchored Nystr\"om surrogate}
\label{sec:anchored-nystrom-surrogate}

\subsubsection{Surrogate construction}

Let $\mcH_k$ denote the reproducing kernel Hilbert space
(RKHS) associated with the covariance kernel $k$.
Given a set of evaluation points $X_n$, we consider a
subset of inducing points
$$
    U_m=\{u_1,\ldots,u_m\}\subset X_n,
    \qquad m\leq n,
$$
and define the corresponding finite-dimensional subspace
$$
    \mcH_m\coloneqq
    \operatorname{span}\{k(\cdot,u):u\in U_m\}.
$$
Following the notation introduced in
Section~\ref{sec:surrogate-modeling-for-noiseless-blackbox-objectives},
we write
$$
    F_m=[f(u_1),\ldots,f(u_m)]^\top,
    \qquad
    k_{U_m}(\cdot)=[k(\cdot,u_1),\ldots,k(\cdot,u_m)]^\top,
$$
and define the kernel matrices
$$
    K_{U_m,U_m}=[k(u_i,u_j)]_{i,j=1}^m,
    \qquad
    K_{X_n,U_m}=[k(x_i,u_j)]_{i=1,j=1}^{n,m},
$$
with $K_{U_m,X_n}=K_{X_n,U_m}^\top$.
We assume throughout that $K_{U_m,U_m}$ is invertible.
Consequently, $\mcH_m$ has dimension $m$, and every
function $g\in\mcH_m$ admits a unique representation
$$
    g(\cdot)
    =\sum_{j=1}^m\alpha_j k(\cdot,u_j)
    =k_{U_m}^\top(\cdot)\boldsymbol{\alpha},
    \qquad \boldsymbol{\alpha}\in\R^m.
$$

A natural surrogate in $\mcH_m$ is the GP posterior mean
conditioned only on the function evaluations at $U_m$,
\begin{equation}
    \mu_{n,\infty}\coloneqq
    k_{U_m}^\top(\cdot)K_{U_m,U_m}^{-1}F_m.
    \label{eq:subset-full-gp}
\end{equation}
We refer to $\mu_{n,\infty}$ as the \emph{subset GP
surrogate}. While this surrogate interpolates $f$ at the
inducing points, it does not incorporate the remaining
function evaluations.

To leverage all available function evaluations while
retaining the approximation space $\mcH_m$, we introduce
the \emph{anchored Nystr\"om surrogate}
\begin{equation}  \mu_{n,\eta}=\mu_{X_n,U_m,\eta}\coloneqq
    \argmin_{g\in\mcH_m}
    \left\{
        \frac{1}{n}\sum_{x\in X_n}|g(x)-f(x)|^2
        +
        \eta\norm{g-\mu_{n,\infty}}_{\mcH_k}^2
    \right\},
    \label{eq:anchored-nystrom-surrogate}
\end{equation}
where $\eta>0$ is the anchor parameter.
The first term penalizes the misfit over all evaluation
points, while the second penalizes deviations from the
subset GP surrogate in the RKHS norm.

\subsubsection{Equivalent formulations}

The following proposition provides an equivalent
variational formulation in terms of function evaluations
and an explicit expression for the anchored Nystr\"om
surrogate. To state it, we introduce the notation
$$
    G_n=[g(x_1),\ldots,g(x_n)]^\top,
    \qquad
    G_m=[g(u_1),\ldots,g(u_m)]^\top,
$$
and write $\norm{v}_A^2=v^\top A v$ for a symmetric
positive-definite matrix $A$.

\begin{proposition}[Equivalent formulations]
\label{prop:anchored-nystrom-surrogate-explicit}
For $\eta>0$, the minimization problem in
\eqref{eq:anchored-nystrom-surrogate} admits a
unique solution, which satisfies
\begin{equation}
    \mu_{n,\eta}
    =
    \argmin_{g\in\mcH_m}
    \left\{
        \frac{1}{n}\norm{G_n-F_n}_2^2
        +
        \eta\norm{G_m-F_m}_{K_{U_m,U_m}^{-1}}^2
    \right\}.
    \label{eq:anchored-nystrom-data-formulation}
\end{equation}
Moreover,
\begin{equation}
    \mu_{n,\eta}
    =k_{U_m}^\top(\cdot)\widehat{\boldsymbol{\alpha}},
    \label{eq:anchored-random-nystrom-explicit}
\end{equation}
where
\begin{equation}
    \widehat{\boldsymbol{\alpha}}
    =
    \left(
        \frac{1}{n}K_{U_m,X_n}K_{X_n,U_m}
        +\eta K_{U_m,U_m}
    \right)^{-1}
    \left(
        \frac{1}{n}K_{U_m,X_n}F_n+\eta F_m
    \right).
    \label{eq:anchored-random-nystrom-coefficients}
\end{equation}
\end{proposition}

The explicit representation in
Proposition~\ref{prop:anchored-nystrom-surrogate-explicit}
shows that the surrogate incorporates all $n$ function
evaluations while requiring the solution of only an
$m$-dimensional linear system.
Note that the construction does not require
$f\in\mcH_k$.

When $f\in\mcH_k$, the anchored Nystr\"om surrogate
admits a further equivalent formulation in terms of
orthogonal projections.
Let $P_m:\mcH_k\to\mcH_m$ denote the orthogonal
projection onto $\mcH_m$.
By the interpolation and reproducing properties,
$$
    \langle f-\mu_{n,\infty},k(\cdot,u_j)\rangle_{\mcH_k}
    =f(u_j)-\mu_{n,\infty}(u_j)=0,
    \qquad j=1,\ldots,m.
$$
Since $\mu_{n,\infty}\in\mcH_m$, it follows that
$$
    \mu_{n,\infty}=P_m f.
$$
Consequently, when $f\in\mcH_k$, the anchored Nystr\"om
surrogate admits the equivalent formulation
\begin{equation}
    \mu_{n,\eta}
    =
    \argmin_{g\in\mcH_m}
    \left\{
        \frac{1}{n}\sum_{x\in X_n}|g(x)-f(x)|^2
        +
        \eta\norm{g-P_m f}_{\mcH_k}^2
    \right\}.
    \label{eq:anchored-nystrom-projection-formulation}
\end{equation}
The anchor penalty is thus a Tikhonov regularization
term centered at the orthogonal projection of $f$
onto $\mcH_m$, rather than at zero.
This formulation will be particularly useful in our
analysis of uniform surrogate approximation.

\subsubsection{Interpretation and limiting cases}

The anchor parameter $\eta$ controls the balance between
fitting all available function evaluations and remaining
close to the subset GP surrogate.
When $\eta=0$, the minimization problem in
\eqref{eq:anchored-nystrom-surrogate} reduces to
an unregularized least-squares problem in $\mcH_m$,
whose unique solution is
\begin{equation}
    \mu_{n,0}\coloneqq
    k_{U_m}^\top(\cdot)
    (K_{U_m,X_n}K_{X_n,U_m})^{-1}
    K_{U_m,X_n}F_n.
    \label{eq:nystrom-gp}
\end{equation}
Since $U_m\subset X_n$, the matrix $K_{X_n,U_m}$
contains the invertible matrix $K_{U_m,U_m}$ as a
submatrix and hence has full column rank.
Thus, $K_{U_m,X_n}K_{X_n,U_m}$ is invertible.
This surrogate coincides with the limiting mean of a
sparse variational GP with inducing points $U_m$ as
the observation noise variance tends to zero
\cite{wild2023connectionsequivalencesnystrommethod}.
We refer to $\mu_{n,0}$ as the \emph{standard noiseless
Nystr\"om surrogate}.

From the explicit expression in
\eqref{eq:anchored-random-nystrom-coefficients},
it follows that
$$
    \lim_{\eta\downarrow 0}\mu_{n,\eta}=\mu_{n,0},
    \qquad
    \lim_{\eta\to\infty}\mu_{n,\eta}=\mu_{n,\infty},
$$
where both limits hold in $\mcH_k$.
Thus, the anchored Nystr\"om surrogate recovers the
standard noiseless Nystr\"om surrogate and the subset
GP surrogate as limiting cases of the anchor parameter.

\subsubsection{Computational complexity}

For fixed input dimension $d$, constructing the anchored
Nystr\"om surrogate requires $O(nm^2)$ operations.
Indeed, constructing the kernel matrices requires
$O(nm)$ operations, forming the matrix
$K_{U_m,X_n}K_{X_n,U_m}$ requires $O(nm^2)$ operations,
and solving the resulting linear system requires
$O(m^3)$ operations.
Since $m\leq n$, the dominant cost is $O(nm^2)$.
Storing the kernel matrices requires $O(nm)$ memory.
Once the coefficients have been computed, evaluating
the surrogate at a new location requires $O(m)$
operations.

The anchored Nystr\"om surrogate has the same asymptotic
computational complexity as the standard noiseless
Nystr\"om surrogate.
The subset GP surrogate is cheaper to construct,
requiring $O(m^3)$ operations, but does not incorporate
the function evaluations outside the inducing point set.
All three surrogates offer computational savings relative
to constructing a full GP surrogate from scratch, which
requires $O(n^3)$ operations and $O(n^2)$ memory,
and whose evaluation at a new location requires $O(n)$
operations, when $m\ll n$.

\subsection{Bayesian optimization with anchored Nystr\"om surrogates}
\label{sec:bayesian-optimization-algorithm}

\subsubsection{Inducing point selection}

We incorporate anchored Nystr\"om surrogates into the
EXPLOIT+ algorithm described in
Section~\ref{sec:unified-scalable-surrogates}.
The acquisition strategy remains unchanged, but the
surrogate is constructed in a low-dimensional space
generated by a subset of the previous evaluation points.

At iteration $t$, the set of previous evaluation points is
\begin{equation}
    X_{t-1}
    =
    \{x_1,\tilde{x}_1,\ldots,x_{t-1},\tilde{x}_{t-1}\}.
    \label{eq:full-dataset}
\end{equation}
We construct an inducing point set $U_t\subset X_{t-1}$
with a prescribed budget $m_t$.
Our construction combines points from the random
exploration and exploitation components of EXPLOIT+.
Let $r_t$ denote the number of inducing points allocated
to random exploration, with
$$
    1\leq r_t\leq \min\{m_t,t-1\},
    \qquad
    m_t-r_t\leq t-1.
$$

\paragraph{Random core}
We select a subset of the random exploration points,
\begin{equation}
    U_t^{\rm rand}
    =
    \{\tilde{x}_i:i\in I_t^{\rm rand}\},
    \qquad
    I_t^{\rm rand}\subset\{1,\ldots,t-1\},
    \qquad
    |I_t^{\rm rand}|=r_t.
    \label{eq:random-core}
\end{equation}
The indices in $I_t^{\rm rand}$ are selected independently
of the locations and function values of the random
exploration points.
Consequently, the selected points are independent draws
from $Q$, a property that is central to our theoretical
analysis.

\paragraph{Exploitation set}
We complement the random core with a subset of the
exploitation points,
\begin{equation}
    U_t^{\rm exploit}
    =
    \{x_i:i\in I_t^{\rm exploit}\},
    \qquad
    I_t^{\rm exploit}\subset\{1,\ldots,t-1\},
    \qquad
    |I_t^{\rm exploit}|=m_t-r_t.
    \label{eq:exploit-core}
\end{equation}
The indices may be selected at random or according to
criteria based on the observed function values or the
spatial distribution of the exploitation points.

The inducing point set is then given by
\begin{equation}
    U_t=U_t^{\rm rand}\cup U_t^{\rm exploit}.
    \label{eq:inducing-point-set}
\end{equation}
Since exploitation points may be repeated, the cardinality
of $U_t$ may be smaller than $m_t$.
When $Q$ has a strictly positive Lebesgue
density, we have almost surely
$$
    r_t\leq |U_t|\leq m_t.
$$
The random core promotes global surrogate accuracy,
while the exploitation points may improve accuracy
in promising regions of the domain.
Our analysis relies only on the random core and
places no restrictions on how exploitation points
are selected.

\subsubsection{Anchored Nystr\"om EXPLOIT+}

Algorithm~\ref{alg:anchored-nystrom-exploit-plus} presents
the resulting Bayesian optimization algorithm.
We initialize the algorithm with $2t_0$ independent
draws from $Q$, assigning $t_0$ points to each of
the exploration and exploitation sets.
At each subsequent iteration $t$, we construct the
inducing point set $U_t$ as described above and write
$$
    \mu_{t-1,\eta}
    \coloneqq
    \mu_{X_{t-1},U_t,\eta}
$$
for the corresponding anchored Nystr\"om surrogate.
As in Section~\ref{sec:anchored-nystrom-surrogate},
we assume that the kernel matrix on the inducing point
set is invertible.

\begin{algorithm}[tbp]
\caption{Anchored Nystr\"om EXPLOIT+}
\label{alg:anchored-nystrom-exploit-plus}
\begin{algorithmic}
\STATE \textbf{Input:} Objective $f$, domain $\mcX$,
kernel $k$, exploration distribution $Q$ with positive
Lebesgue density on $\mcX$, number of iterations $T$,
initialization parameter $1\leq t_0<T$, inducing point
budgets $(m_t,r_t)$, and anchor parameter $\eta>0$.
\STATE \textbf{Initialize:} Draw
$x_i,\tilde{x}_i\iid Q$, $i=1,\ldots,t_0$.
\STATE Set $X_{t_0}=\{x_1,\tilde{x}_1,\ldots,
x_{t_0},\tilde{x}_{t_0}\}$ and evaluate $f$ on $X_{t_0}$. 
\FOR{$t=t_0+1,\ldots,T$}
    \STATE Construct $U_t^{\rm rand}$ and
    $U_t^{\rm exploit}$ satisfying conditions \eqref{eq:random-core}
    and \eqref{eq:exploit-core}.
    \STATE Set $U_t=U_t^{\rm rand}\cup U_t^{\rm exploit}$.
    \STATE Construct the anchored Nystr\"om surrogate
    $\mu_{t-1,\eta}$ using $X_{t-1}$ and $U_t$.
    \STATE Select
    $x_t\in\argmax_{x\in\mcX}\mu_{t-1,\eta}(x)$.
    \STATE Draw $\tilde{x}_t\sim Q$ independently.
    \STATE Evaluate $f$ at the new evaluation points.
    \STATE Set $X_t=X_{t-1}\cup\{x_t,\tilde{x}_t\}$.
\ENDFOR
\RETURN $\widehat{x}_T\in\argmax_{x\in X_T}f(x)$. 
\end{algorithmic}
\end{algorithm}

Note that the algorithm returns the best observed point
rather than a maximizer of the final surrogate.
Each iteration requires at most two function evaluations,
since previously evaluated points need not be evaluated
again in the noiseless regime.

Since $t\leq n_t\leq 2t$ almost surely, the complexity
analysis in Section~\ref{sec:anchored-nystrom-surrogate}
implies that constructing the surrogate at iteration
$t$ requires $O(tm_t^2)$ operations and $O(tm_t)$
memory, while evaluating it at a new location
requires $O(m_t)$ operations.
The schedules for $m_t$ and $r_t$ control the trade-off
between computational cost and surrogate accuracy.
In Section~\ref{sec:uniform-surrogate-approximation},
we investigate this trade-off theoretically, focusing
on the regime in which the inducing point budget grows
sublinearly with the number of function evaluations.

\subsection{Posterior approximation with anchored Nystr\"om surrogates}
\label{sec:posterior-approximation-with-anchored-nystrom-surrogates}

The acquisition strategy in
Algorithm~\ref{alg:anchored-nystrom-exploit-plus}
can also be used for posterior approximation when $f$
represents the logarithm of an unnormalized posterior
density. After $T$ iterations, we construct an inducing
point set $U_{T+1}\subset X_T$ following the selection
procedure in Section~\ref{sec:bayesian-optimization-algorithm}
and define the final surrogate
$$
    \mu_{T,\eta}\coloneqq\mu_{X_T,U_{T+1},\eta}.
$$
This construction does not require any additional
evaluations of $f$.
Following the approach described in
Section~\ref{sec:posterior-approximation-objective},
we define the approximate posterior density
\begin{equation}
    \pi_{T,\eta}(x)
    =
    \frac{\exp(\mu_{T,\eta}(x))}{Z_{\pi_{T,\eta}}},
    \qquad
    Z_{\pi_{T,\eta}}
    =
    \int_{\mcX}\exp(\mu_{T,\eta}(x))\,dx.
    \label{eq:anchored-posterior}
\end{equation}
Posterior sampling and the estimation of posterior
expectations can then be performed using standard
Monte Carlo methods.
For fixed input dimension, evaluating the unnormalized
approximate posterior density requires $O(m_{T+1})$
operations, compared with $O(n_T)$ for the corresponding
full GP surrogate. These computational savings are
particularly relevant when posterior inference requires
many evaluations of the surrogate.

\section{Theoretical guarantees}
\label{sec:theoretical-guarantees}

Section~\ref{sec:uniform-surrogate-approximation}
establishes uniform approximation bounds for anchored
Nystr\"om surrogates, including convergence rates
under a sublinear growth constraint on the dimension
of the surrogate space.
Building on these results,
Section~\ref{sec:simple-regret-approximation} derives
simple regret bounds for Bayesian optimization, and
Section~\ref{sec:posterior-approximation} establishes
Hellinger distance bounds for posterior approximation.

\subsection{Uniform surrogate approximation}
\label{sec:uniform-surrogate-approximation}

We first establish a deterministic approximation bound
for arbitrary evaluation and inducing point sets.
We then exploit the random exploration component of
Algorithm~\ref{alg:anchored-nystrom-exploit-plus} to
derive high-probability approximation rates and
investigate their dependence on the kernel smoothness
and the dimension of the surrogate space.

\subsubsection{Deterministic approximation bound}

Recall that $P_m:\mcH_k\to\mcH_m$ denotes the
orthogonal projection onto the space generated by
the kernel translates centered at $U_m$.
The \emph{power function} associated with $U_m$ is
defined by
\begin{equation}
    p_{U_m}(x)
    \coloneqq
    \norm{(I-P_m)k(\cdot,x)}_{\mcH_k},
    \qquad x\in\mcX.
    \label{eq:power-function}
\end{equation}
Equivalently, the power function satisfies
$$
    p_{U_m}(x)
    =
    \sup_{\norm{g}_{\mcH_k}\leq 1}
    |g(x)-(P_mg)(x)|.
$$
It thus quantifies the worst-case pointwise interpolation
error over the unit ball of $\mcH_k$.
When $K_{U_m,U_m}$ is invertible, it can also be
expressed as
$$
    p_{U_m}(x)^2
    =
    k(x,x)
    -
    k_{U_m}^\top(x)K_{U_m,U_m}^{-1}k_{U_m}(x).
$$
In view of \eqref{eq:gp_posterior_covariance},
the power function coincides with the GP posterior
standard deviation conditioned on the function
evaluations at $U_m$; see
\cite[Section~3.4]{kanagawa2018gaussian}.

The following theorem establishes a uniform approximation
bound for the anchored Nystr\"om surrogate in terms of
the power function associated with the inducing point
set. Throughout the paper, we use
$\norm{\cdot}_{L^\infty(\mcX)}$ to denote the uniform norm.

\begin{theorem}[Deterministic approximation bound]
\label{thm:anchored-nystrom-approximation}
Let $f\in\mcH_k$ with $\norm{f}_{\mcH_k}\leq B$,
and let
$$
    \kappa^2\coloneqq\sup_{x\in\mcX}k(x,x).
$$
Consider arbitrary evaluation and inducing point sets
$U_m\subset X_n$ with $K_{U_m,U_m}$ invertible.
For any $\eta>0$, the anchored Nystr\"om surrogate
$\mu_{n,\eta}$ satisfies
\begin{equation}
    \begin{aligned}
    \norm{f-\mu_{n,\eta}}_{L^\infty(\mcX)}
    \leq\left(1+\frac{\kappa}{2\sqrt{\eta}}\right) \norm{f-P_mf}_{L^\infty(\mcX)}
    \leq
    B\left(1+\frac{\kappa}{2\sqrt{\eta}}\right)
    \norm{p_{U_m}}_{L^\infty(\mcX)}.
    \end{aligned}
    \label{eq:anchored-random-nystrom-power-bound}
\end{equation}
\end{theorem}

The first inequality in
\eqref{eq:anchored-random-nystrom-power-bound}
shows that, for fixed $\eta>0$, incorporating additional
function evaluations can increase the uniform approximation
error of the subset GP surrogate by at most a factor
of $1+\kappa/(2\sqrt{\eta})$, regardless of the number
and location of these evaluations.
The second inequality allows us to exploit classical
approximation results for kernel interpolation to derive
convergence rates for the anchored Nystr\"om surrogate.
The multiplicative factor deteriorates as $\eta\downarrow0$,
and hence the theorem does not provide approximation
guarantees for the standard noiseless Nystr\"om surrogate.

\subsubsection{Approximation rates with random exploration}

To translate the deterministic approximation bound into
convergence rates, we quantify the coverage of the domain
by the inducing point set using its \emph{fill distance},
defined by
$$
    h_{U_m}
    \coloneqq
    \sup_{x\in\mcX}\min_{u\in U_m}\norm{x-u}_2.
$$
The relationship between the fill distance and the power
function depends on the regularity of the kernel.
We capture this relationship through the following
assumption.

\begin{assumption}[Power-function decay]
\label{ass:power-function-decay}
There exist constants $C_k,h_0>0$ and an increasing
function $\psi_k:(0,h_0]\to(0,\infty)$ with
$\lim_{h\downarrow 0}\psi_k(h)=0$ such that, for every
finite nonempty set $U_m\subset\mcX$ with
$h_{U_m}\leq h_0$,
$$
    \norm{p_{U_m}}_{L^\infty(\mcX)}
    \leq C_k\psi_k(h_{U_m}).
$$
\end{assumption}

Recall from Section~\ref{sec:bayesian-optimization-algorithm}
that the inducing point set $U_t$ contains a random core
$U_t^{\rm rand}$ consisting of $r_t$ independent draws
from the exploration distribution $Q$.
Since $U_t^{\rm rand}\subset U_t$, we have
$$
    h_{U_t}\leq h_{U_t^{\rm rand}}.
$$
We can therefore control the fill distance of the
inducing point set without making any assumptions on
the distribution of the exploitation points.

\begin{theorem}[Approximation rates with random exploration]
\label{thm:anchored-random-nystrom-rate}
Suppose that:
\begin{enumerate}
    \item $\mcX$ is the closure of a bounded Lipschitz
    domain in $\R^d$ satisfying an interior cone condition;
    \item $Q$ has a Lebesgue density bounded below by
    a positive constant on $\mcX$;
    \item $k$ satisfies
    Assumption~\ref{ass:power-function-decay};
    \item $f\in\mcH_k$ with $\norm{f}_{\mcH_k}\leq B$.
\end{enumerate}

Consider Algorithm~\ref{alg:anchored-nystrom-exploit-plus}
with deterministic inducing point budgets $(m_t,r_t)$
and anchor parameter $\eta>0$. Assume $K_{U_t, U_t} \succ 0$ for all $t_0 < t \le T+1$. 
Let $\delta\in(0,1)$.
There exists a constant $C>0$, independent of
$t$, $T$, and $\delta$, such that, with probability
at least $1-\delta$, simultaneously for all
$t_0<t\leq T+1$ satisfying
$$
    C\left(\frac{\log(eT/\delta)}{r_t}\right)^{1/d}
    \leq h_0,
$$
we have
\begin{equation}
    \norm{f-\mu_{t-1,\eta}}_{L^\infty(\mcX)}
    \leq
    BC_k\left(1+\frac{\kappa}{2\sqrt{\eta}}\right)
    \psi_k\left(
        C\left(\frac{\log(eT/\delta)}{r_t}\right)^{1/d}
    \right),
    \label{eq:anchored-random-nystrom-rate}
\end{equation}
where $\kappa$ is defined in
Theorem~\ref{thm:anchored-nystrom-approximation}.

In particular, if $\eta>0$ is fixed and
\begin{equation}
    m_t=\Theta(t^\alpha),
    \qquad
    r_t=\Theta(t^\alpha),
    \qquad
    0<\alpha<1,
    \label{eq:inducing-point-growth}
\end{equation}
 then, for a possibly larger constant $C>0$, 
\begin{equation}
    \norm{f-\mu_{t-1,\eta}}_{L^\infty(\mcX)}
    \leq
    C\psi_k\left(
        C\left(\frac{\log(eT/\delta)}{t^\alpha}\right)^{1/d}
    \right),
    \label{eq:anchored-random-nystrom-rate-simplified}
\end{equation}
simultaneously for all $t_0< t \leq T+1$ for which the
argument of $\psi_k$ does not exceed $h_0$. 
\end{theorem}

Theorem~\ref{thm:anchored-random-nystrom-rate} shows
that convergence can be achieved even when the
dimension of the surrogate space grows sublinearly
with the number of function evaluations.
For example, schedules satisfying
\eqref{eq:inducing-point-growth} are given by
$$
    m_t=\lceil\rho(t-1)^\alpha\rceil,
    \qquad
    r_t=\max\{1,\lfloor\gamma m_t\rfloor\},
$$
where $\rho > 0$ and $0<\gamma\leq1$.
The parameter $\rho$ controls the inducing point
budget, while $\gamma$ controls the proportion
allocated to random exploration.

Under these growth conditions, constructing the
surrogate at iteration $t$ requires $O(t^{1+2\alpha})$
operations and $O(t^{1+\alpha})$ memory, while
evaluating it at a new location requires $O(t^\alpha)$
operations.
Thus, any $\alpha\in(0,1)$ yields asymptotic savings
relative to constructing a full GP surrogate from
scratch, while $\alpha<1/2$ also yields savings in
surrogate construction relative to incremental
Cholesky updates of a full GP with fixed kernel
hyperparameters.
The choice of $\alpha$ therefore affects both the
computational cost and the guaranteed approximation
rate.

\subsubsection{Kernel-specific rates}
We now specialize
Theorem~\ref{thm:anchored-random-nystrom-rate}
to the two kernels introduced in
Section~\ref{sec:surrogate-modeling-for-noiseless-blackbox-objectives}.
Throughout, we fix $\eta>0$ and consider inducing
point budgets satisfying
\eqref{eq:inducing-point-growth}.

\begin{corollary}[Mat\'ern approximation rate]
\label{cor:anchored-random-nystrom-matern}
Suppose that $k$ is a Mat\'ern kernel with smoothness
parameter $\nu>0$ and that the remaining assumptions of
Theorem~\ref{thm:anchored-random-nystrom-rate}
hold.
There exists a constant $C>0$ such that, with
probability at least $1-\delta$, simultaneously
for all $t_0<t\leq T+1$ with sufficiently small
$\log(eT/\delta)/t^\alpha$,
\begin{equation}
    \norm{f-\mu_{t-1,\eta}}_{L^\infty(\mcX)}
    \leq
    C\left(
        \frac{\log(eT/\delta)}{t^\alpha}
    \right)^{\nu/d}.
    \label{eq:anchored-random-nystrom-matern}
\end{equation}
\end{corollary}

\begin{proof}
The RKHS of the Mat\'ern kernel is norm-equivalent to the Sobolev space of order $\nu+d/2$. Assumption~\ref{ass:power-function-decay} on the power function is satisfied with $\psi_k(h) = h^{\nu}$; see 
\cite[Theorem~5.14]{wu1993local}. 
The result follows from
\eqref{eq:anchored-random-nystrom-rate-simplified}.
\end{proof}

\begin{corollary}[Squared-exponential approximation rate]
\label{cor:anchored-random-nystrom-se}
Suppose that $k$ is a squared-exponential kernel and that the remaining assumptions of
Theorem~\ref{thm:anchored-random-nystrom-rate} hold. There exist constants $C,c>0$ such that, with probability at least $1-\delta$, simultaneously for all $t_0<t\leq T+1$ with sufficiently small
$\log(eT/\delta)/t^\alpha$,
\begin{equation}
    \norm{f-\mu_{t-1,\eta}}_{L^\infty(\mcX)}
    \leq
    C\exp\left(
        -c\left(
            \frac{t^\alpha}{\log(eT/\delta)}
        \right)^{1/(2d)}\log\left(\frac{t^\alpha}{\log(eT/\delta)} \right) 
    \right).
    \label{eq:anchored-random-nystrom-se}
\end{equation}
\end{corollary}

\begin{proof}
By \cite[Theorem~6.4]{rieger2010sampling},
the squared-exponential kernel satisfies
Assumption~\ref{ass:power-function-decay}
with $\psi_k(h)=\exp(-c_0h^{-1/2}\log(1/h))$ for some
constant $c_0>0$.
The result follows from
\eqref{eq:anchored-random-nystrom-rate-simplified}. 
\end{proof}

The two corollaries illustrate how the kernel smoothness
determines the convergence behavior of the anchored
Nystr\"om surrogate.
For the Mat\'ern kernel, the uniform approximation
error decays, up to logarithmic factors, at rate
$t^{-\alpha\nu/d}$, whereas the squared-exponential
kernel yields an exponential-type rate.
In both cases, the anchored Nystr\"om surrogate
retains the approximation guarantees of the subset GP
surrogate while incorporating all available function
evaluations.
We next investigate the implications of these
approximation guarantees for Bayesian optimization
and posterior approximation.

\subsection{Simple regret bounds for Bayesian optimization}
\label{sec:simple-regret-approximation}

We now investigate the implications of uniform surrogate
approximation for Bayesian optimization.
Recall that Algorithm~\ref{alg:anchored-nystrom-exploit-plus}
selects an exploitation point by maximizing the current
anchored Nystr\"om surrogate and returns the best observed
point after $T$ iterations.
The following theorem translates the approximation rates
established in Section~\ref{sec:uniform-surrogate-approximation}
into simple regret bounds.

\begin{theorem}[Simple regret bounds]
\label{thm:anchored-random-nystrom-regret}
Under the assumptions of Theorem~\ref{thm:anchored-random-nystrom-rate}, fix $\eta>0$ and consider inducing point budgets satisfying \eqref{eq:inducing-point-growth}. There exists a constant $C>0$, independent of $T$ and $\delta$, such that, with probability at least
$1-\delta$,
\begin{equation}
    S_T
    \leq
    C\psi_k\left(
        C\left(
            \frac{\log(eT/\delta)}{T^\alpha}
        \right)^{1/d}
    \right),
    \label{eq:anchored-random-nystrom-regret}
\end{equation}
provided that the argument of $\psi_k$ does not exceed
$h_0$. 
\end{theorem}

\begin{proof}
Since $x_T$ maximizes $\mu_{T-1,\eta}$ and
$\widehat{x}_T$ maximizes $f$ over $X_T$, we have
\begin{align*}
    S_T
    \leq f(x^\star)-f(x_T)\leq
    (f-\mu_{T-1,\eta})(x^\star)
    +(\mu_{T-1,\eta}-f)(x_T)\leq
    2\norm{f-\mu_{T-1,\eta}}_{L^\infty(\mcX)}.
\end{align*}
The result follows from \eqref{eq:anchored-random-nystrom-rate-simplified}.
\end{proof}

Combining the proof of
Theorem~\ref{thm:anchored-random-nystrom-regret}
with Corollaries~\ref{cor:anchored-random-nystrom-matern}
and \ref{cor:anchored-random-nystrom-se},
we obtain explicit simple regret bounds for the
Mat\'ern and squared-exponential kernels.
Under the respective assumptions, with probability
at least $1-\delta$, for sufficiently small
$\log(eT/\delta)/T^\alpha$, we have
\begin{align}
    S_T
    &\leq
    C\left(
        \frac{\log(eT/\delta)}{T^\alpha}
    \right)^{\nu/d},
    &&\text{Mat\'ern kernel},
    \label{eq:anchored-random-nystrom-regret-matern}\\
    S_T
    &\leq
    C\exp\left(
        -c\left(
            \frac{T^\alpha}{\log(eT/\delta)}
        \right)^{1/(2d)}\log\left(\frac{T^\alpha}{\log(eT/\delta)} \right)
    \right),
    &&\text{SE kernel},
    \label{eq:anchored-random-nystrom-regret-se}
\end{align}
for constants $C,c>0$ independent of $T$ and $\delta$. These bounds establish convergence of anchored Nystr\"om EXPLOIT+ even when the dimension of the surrogate space grows sublinearly with the number of function evaluations. 

\subsection{Hellinger distance bounds for posterior approximation}
\label{sec:posterior-approximation}

We now investigate the implications of uniform surrogate
approximation for Bayesian inference.
We first establish a stability result that relates
the Hellinger distance between the true and approximate
posterior distributions to the uniform approximation
error of the log-posterior density.
This result is independent of the particular surrogate
construction.

\begin{proposition}[Stability of surrogate posterior measures]
\label{prop:stability-surrogate-posterior-measures}
Let $f,\mu:\mcX\to\R$ be measurable functions with
$$
    0<\int_{\mcX}\exp(f(x))\,dx<\infty,
    \qquad
    \varepsilon\coloneqq
    \norm{f-\mu}_{L^\infty(\mcX)}<\infty.
$$
Then the probability densities $\pi\propto\exp(f)$
and $\pi_\mu\propto\exp(\mu)$ are well-defined and satisfy
\begin{equation}
    d_H(\pi,\pi_\mu)
    \leq
    \sqrt{1-\exp(-\varepsilon^2/8)}
    \leq
    \frac{\varepsilon}{2\sqrt{2}}.
    \label{eq:hellinger-uniform-bound}
\end{equation}
\end{proposition}

Combining this stability result with the uniform approximation bounds established in Section~\ref{sec:uniform-surrogate-approximation}, we obtain convergence guarantees for the approximate
posterior density $\pi_{T,\eta}$ defined in \eqref{eq:anchored-posterior}.

\begin{theorem}[Hellinger distance bounds]
\label{thm:posterior-rate-for-anchored-nystrom-surrogates}
Under the assumptions of
Theorem~\ref{thm:anchored-random-nystrom-rate},
fix $\eta>0$ and consider inducing point budgets
satisfying \eqref{eq:inducing-point-growth}.
There exists a constant $C>0$, independent of $T$
and $\delta$, such that, with probability at least
$1-\delta$,
\begin{equation}
    d_H(\pi,\pi_{T,\eta})
    \leq
    C\psi_k\left(
        C\left(
            \frac{\log(eT/\delta)}{T^\alpha}
        \right)^{1/d}
    \right),
    \label{eq:posterior-rate-anchored-nystrom}
\end{equation}
provided that the argument of $\psi_k$ does not exceed
$h_0$.
\end{theorem}

\begin{proof}
By Proposition~\ref{prop:stability-surrogate-posterior-measures},
$$
    d_H(\pi,\pi_{T,\eta})
    \leq
    \frac{1}{2\sqrt{2}}
    \norm{f-\mu_{T,\eta}}_{L^\infty(\mcX)}.
$$
The final surrogate $\mu_{T,\eta}$ is constructed
from $X_T$ and $U_{T+1}$. The result thus follows by applying Theorem~\ref{thm:anchored-random-nystrom-rate} with $t=T+1$.
\end{proof}

Combining the proof of
Theorem~\ref{thm:posterior-rate-for-anchored-nystrom-surrogates}
with Corollaries~\ref{cor:anchored-random-nystrom-matern}
and \ref{cor:anchored-random-nystrom-se},
we obtain explicit Hellinger distance bounds for the
Mat\'ern and squared-exponential kernels.
Under the respective assumptions, with probability
at least $1-\delta$, for sufficiently small
$\log(eT/\delta)/T^\alpha$, we have
\begin{align}
    d_H(\pi,\pi_{T,\eta})
    &\leq
    C\left(
        \frac{\log(eT/\delta)}{T^\alpha}
    \right)^{\nu/d},
    &&\text{Mat\'ern kernel},
    \label{eq:posterior-rate-anchored-nystrom-matern}\\
    d_H(\pi,\pi_{T,\eta})
    &\leq
    C\exp\left(
        -c\left(
            \frac{T^\alpha}{\log(eT/\delta)}
        \right)^{1/(2d)}\log\left(\frac{T^\alpha}{\log(eT/\delta)} \right)
    \right),
    &&\text{SE kernel},
    \label{eq:posterior-rate-anchored-nystrom-se}
\end{align}
for constants $C,c>0$ independent of $T$ and $\delta$. Thus, the convergence guarantees established for Bayesian optimization and posterior approximation exhibit the same dependence on the kernel smoothness and the growth of the surrogate dimension.

\section{Numerical experiments}
\label{sec:numerical-experiments}

We investigate the approximation accuracy and computational
efficiency of anchored Nystr\"om surrogates in three
numerical settings.
Section~\ref{sec:1d-surrogate-numerical-experiments}
studies the effect of the anchor parameter on surrogate
accuracy for two univariate test functions with randomly
selected inducing points.
Section~\ref{sec:bayesian-optimization-numerical-experiments}
compares the simple regret of anchored Nystr\"om,
subset GP, and standard noiseless Nystr\"om surrogates
for three benchmark optimization functions using the
EXPLOIT+ algorithm.
We also compare runtimes to assess the computational
efficiency of the anchored Nystr\"om surrogate.
Section~\ref{sec:posterior-approximation-numerical-experiments}
presents a posterior approximation example in which
accuracy is assessed in Hellinger distance.
Additional experiments and implementation details are
deferred to Appendix~\ref{app:appendix-additional-experiments-implementation-details}.
The code for reproducing the numerical experiments in this paper is available at
\url{https://github.com/StephenYin01/nystrom_bo}.

\subsection{Surrogate approximation for univariate test functions}
\label{sec:1d-surrogate-numerical-experiments}
We first study the approximation performance of the anchored Nystr\"om surrogate on two test functions: the Gramacy \& Lee (2012) function on $[0.5,2.5]$ and the Higdon (2002) and Gramacy \& Lee (2008) function (hereafter, modified Higdon) on $[0,20]$. The test functions used in this and the next subsection are taken from the virtual library of simulation experiments available at \url{https://www.sfu.ca/~ssurjano/index.html}.
For Gramacy \& Lee, we use the SE kernel given the infinite differentiability of the function.
For modified Higdon, we use the Mat\'ern kernel with smoothness parameter $\nu=1.5$.
The latter example allows us to investigate empirical performance when the target function has a jump discontinuity and thus falls outside our theoretical assumptions.

\begin{figure}[htbp]
    \centering
    \includegraphics[width=0.95\textwidth]{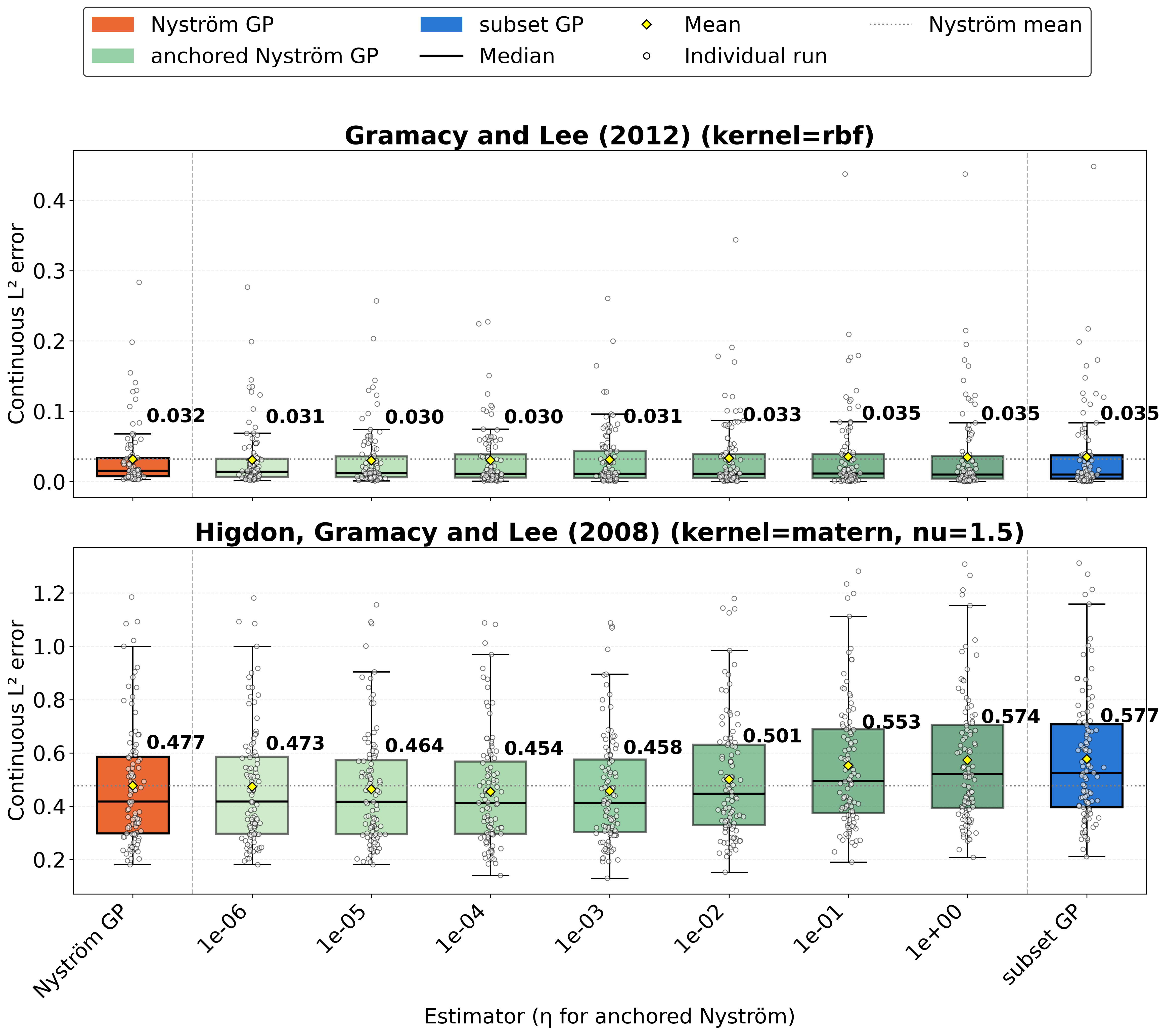}
    \caption{
    Comparison of different surrogate choices to model the Gramacy \& Lee (2012) function ($m = 50$, $n = 100$) and the Higdon, Gramacy \& Lee (2008) function ($m = 50$, $n = 100$). We use fixed (lengthscale, outputscale) kernel hyperparameters of $(0.1, 1.0)$ for Gramacy \& Lee and $(0.5, 1.0)$ for modified Higdon. Best mean performance occurs at $\eta=10^{-4},10^{-5}$ for Gramacy \& Lee and at $\eta=10^{-4}$ for modified Higdon. 
    Black numbers next to each boxplot denote the mean. Results are over $100$ shared random seeds.}
    \label{fig:GL2012-HGL2008}
\end{figure}

For each test function, we fit the subset GP surrogate, the standard noiseless Nystr\"om surrogate, and the anchored Nystr\"om surrogate for various values of $\eta=10^i$, $i=-6,\ldots,0$, using uniformly distributed random design and inducing points. Figure~\ref{fig:GL2012-HGL2008} shows the $L^2$
approximation errors for both functions across
$100$ shared random seeds. We observe that the subset GP
surrogate exhibits higher variability in the approximation error relative to the standard noiseless Nystr\"om GP surrogate, and that anchoring reduces this variability for suitable intermediate values of $\eta$.

Consistent with the limiting cases discussed in
Section~\ref{sec:anchored-nystrom-surrogate},
the performance of the anchored Nystr\"om surrogate
approaches that of the subset GP surrogate and the
standard noiseless Nystr\"om surrogate for large and
small values of $\eta$, respectively.
Interestingly, intermediate values of $\eta$ in the range $[10^{-5},10^{-3}]$ yield a slight reduction in mean $L^2$ error compared with both limiting surrogates. These observations motivate our choice of $\eta=10^{-3}$ or $10^{-4}$ for selected comparisons in the subsequent numerical experiments.

Finally, we compare the time required to construct the three low-dimensional surrogates and the full GP surrogate. Table~\ref{tab:construction-runtime} reports the
construction times in milliseconds for both test
functions. The results demonstrate the computational savings relative to the full GP surrogate and indicate that anchoring incurs little additional computational cost relative to the standard noiseless Nystr\"om surrogate.

\begin{table}[htbp]\label{tab:construction-runtime}
\footnotesize
\caption{CPU runtime comparison of surrogate construction on the Gramacy \& Lee and modified Higdon functions with $n=2000$ design points and $m=45$ inducing points on an Apple M5 Pro chip. Results are averaged over $100$ shared seeds.}
\begin{center}
  \begin{tabular}{lcc}
        \toprule
        \textsc{Surrogate Method} & \textsc{Gramacy \& Lee} & \textsc{Modified Higdon} \\
         & \textsc{time (ms)} $\pm$ SD & \textsc{time (ms)} $\pm$ SD \\
        \midrule
        \textsc{Subset GP}        & $0.047 \pm 0.006$ & $0.036 \pm 0.011$ \\
        \textsc{Nystr\"om GP}             & $13.1 \pm 4.9$    & $12.5 \pm 4.2$ \\
        \textsc{Anchored Nystr\"om GP}    & $14.2 \pm 6.9$    & $13.3 \pm 3.9$ \\
        \textsc{Full GP}               & $225.8 \pm 30.0$  & $242.8 \pm 26.5$ \\
        \bottomrule
    \end{tabular}
\end{center}

\end{table}

\subsection{Bayesian optimization for benchmark functions}
\label{sec:bayesian-optimization-numerical-experiments}
We consider three six-dimensional benchmark
optimization functions: Ackley, Levy, and Rastrigin.
We negate the standard formulations of these functions
to remain in the maximization setting.
Each function has many local maxima but a unique global
maximum, posing difficulties for standard optimization
algorithms. We use the box domains
$[-32.768,32.768]^d$, $[-10,10]^d$, and $[-5.12,5.12]^d$
for Ackley, Levy, and Rastrigin, respectively.
We approximate the functions using the SE kernel with
lengthscale and outputscale determined a priori
(see Remark~\ref{rem:aprior-lengthscale-outputscale}).
We run Algorithm~\ref{alg:anchored-nystrom-exploit-plus}
with $t_0=30$ (corresponding to $60$ initial design points)
and $T=2000$ over $36$ shared random seeds for each
test function.
 In this and the next subsection, each of the three surrogate constructions adheres to the convention of having separate exploitation and random streams of points. For simplicity, inducing points for both streams are selected uniformly at random up to the prescribed budgets $r_t$ and $m_t - r_t$ for the random core and the exploitation set, respectively. Additionally, the exploration distribution $Q$ is taken to be the uniform distribution over the relevant domain.

\begin{figure}[htbp]
    \centering
    \includegraphics[width=0.48\textwidth]{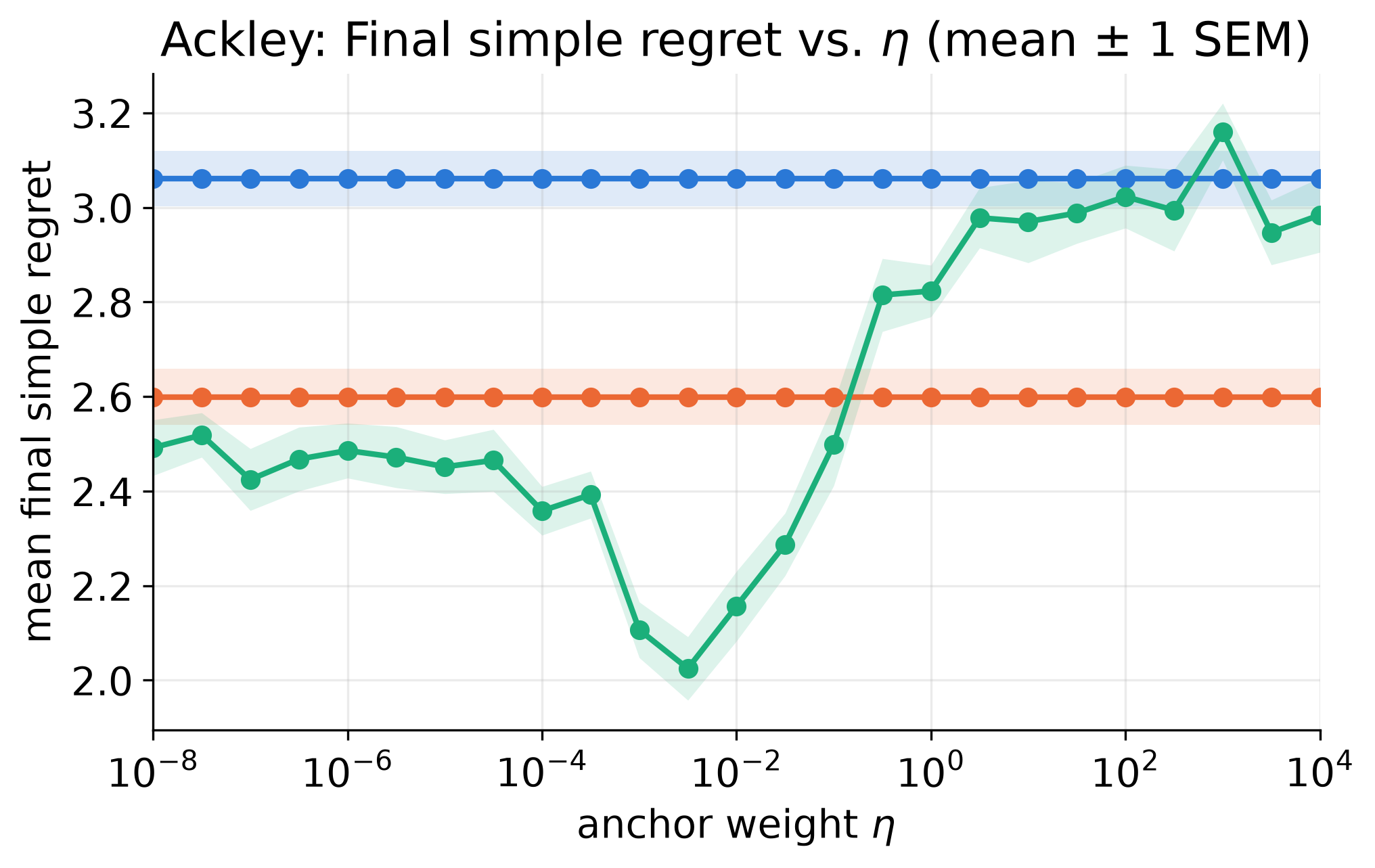}
    \includegraphics[width=0.48\textwidth]{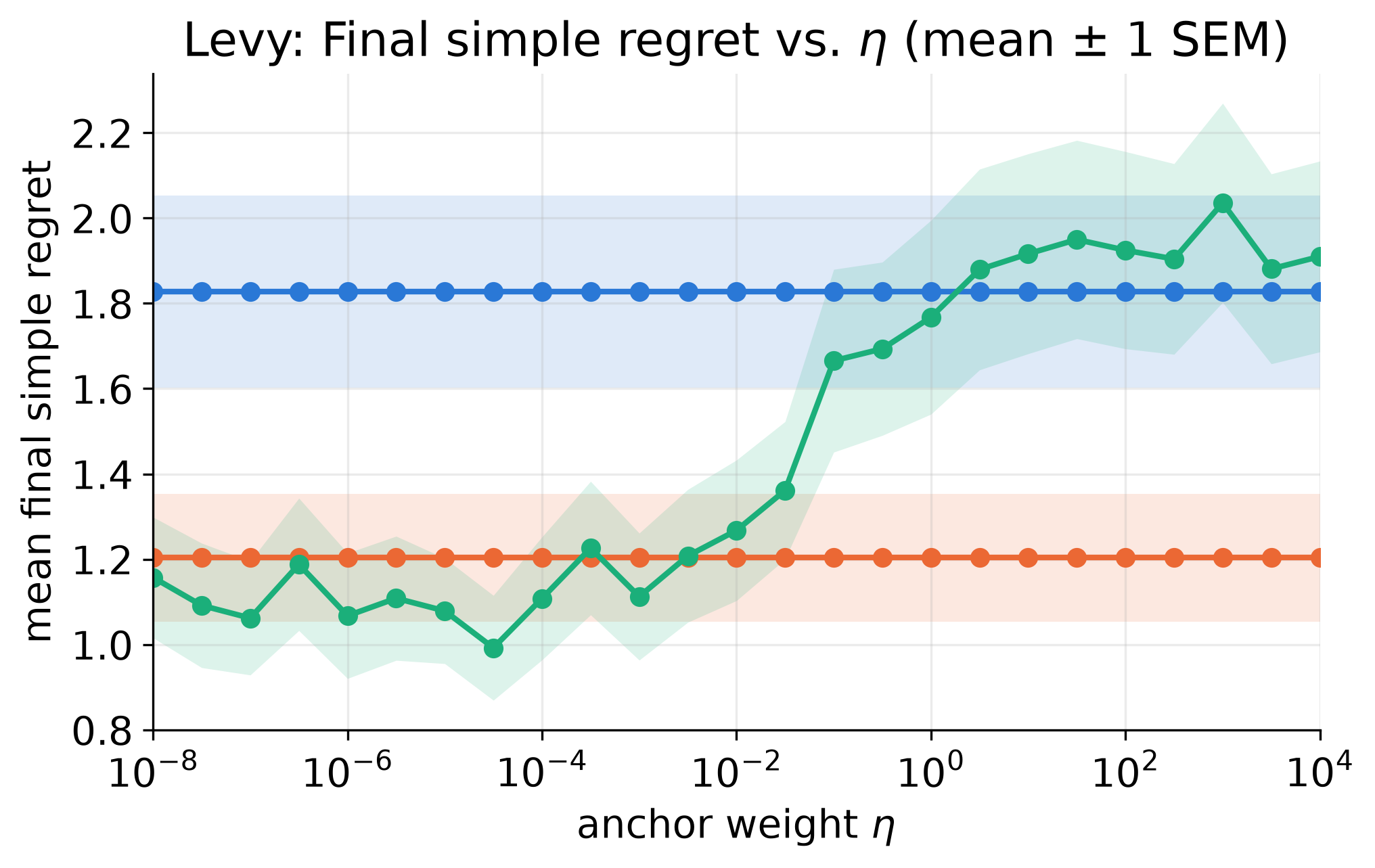}
    \includegraphics[width=0.63\textwidth]{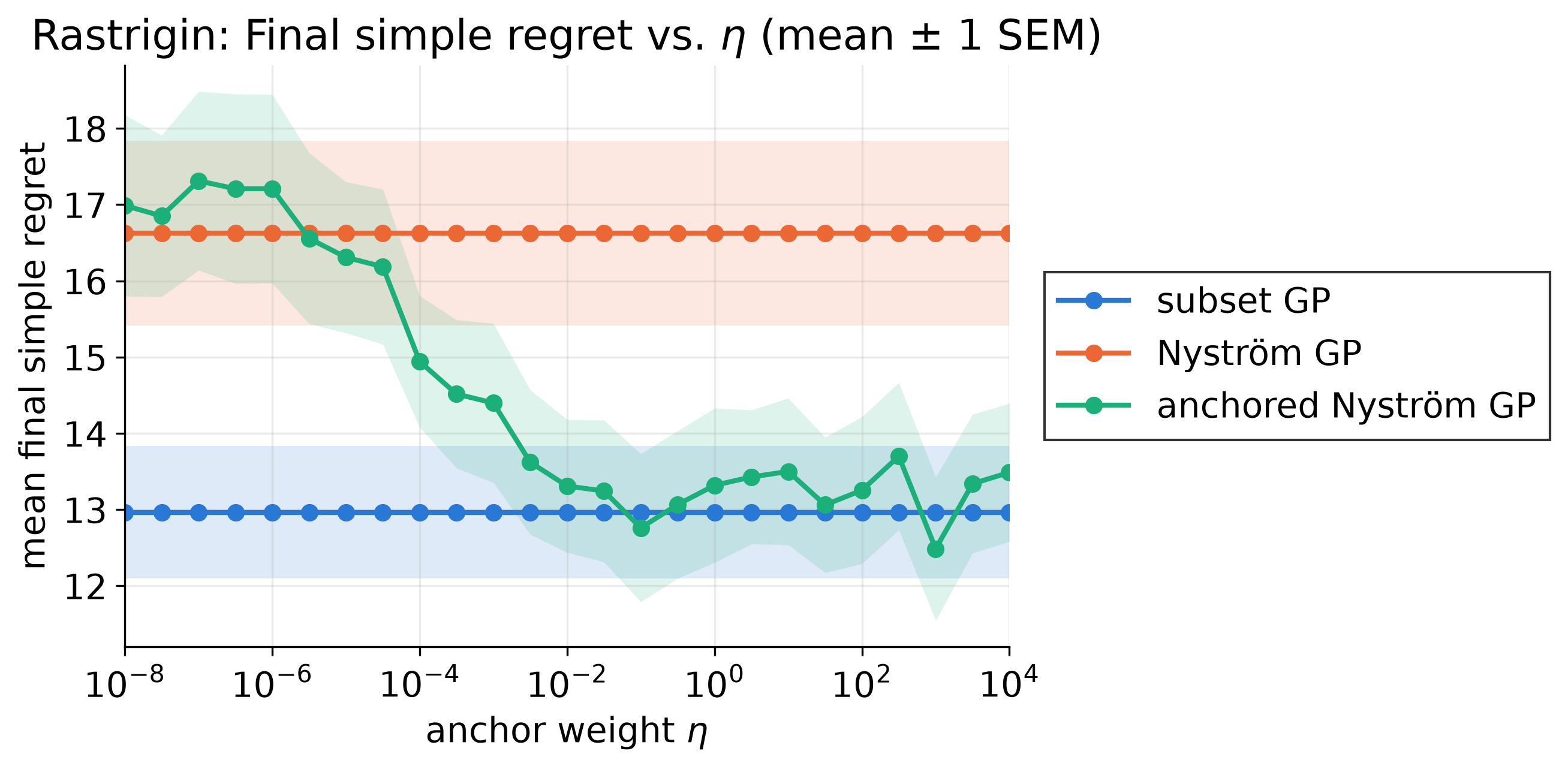}
    \caption{Comparison of final simple regrets over varying values of $\eta$ for anchored Nystr\"om GP on the Ackley, Levy, and Rastrigin benchmark optimization functions. Results are averaged over $36$ seeds. Algorithm hyperparameters are discussed in Appendix~\ref{app:appendix-additional-experiments-implementation-details}.}
    \label{fig:ackley-levy-rastrigin-comparison}
\end{figure}

Figure~\ref{fig:ackley-levy-rastrigin-comparison}
compares the final simple regret of the three surrogate constructions, with $\eta=10^i$ for
$i=-8,-7.5,\ldots,4$ in the anchored Nystr\"om surrogate. For all three test functions, the performance of the anchored Nystr\"om surrogate is comparable to that of the standard noiseless Nystr\"om surrogate for small $\eta$ and to that of the subset GP surrogate for large $\eta$. This holds both when the subset GP surrogate achieves better mean performance than the standard noiseless Nystr\"om surrogate (Rastrigin) and when the reverse is true (Ackley and Levy). For the Ackley function, intermediate values around $\eta=10^{-3}$ yield smaller mean simple regret than both limiting surrogates.

\begin{figure}[htbp]
    \centering
    \includegraphics[width=0.9\textwidth]{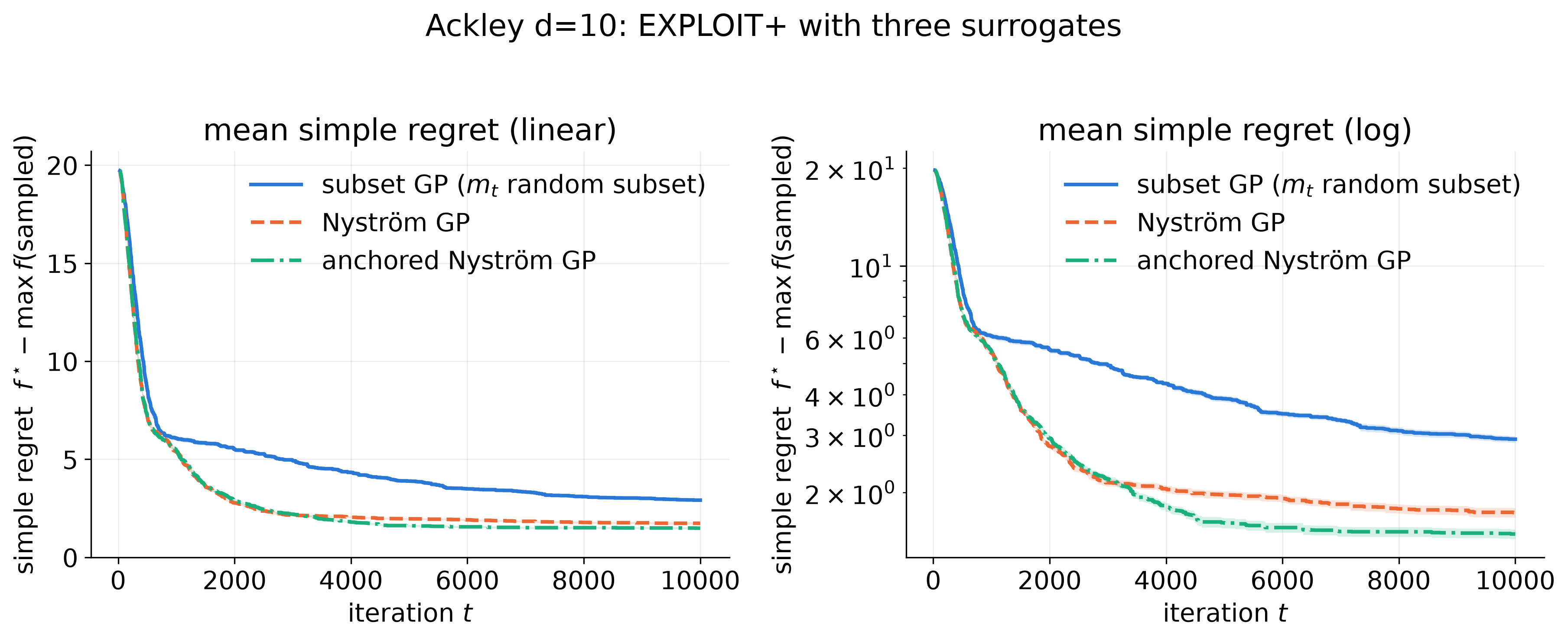}
    \caption{A longer run of BO on the Ackley function in $d=10$. Anchored Nystr\"om GP uses $\eta=10^{-3}$ and achieves the best simple regret after $10{,}000$ iterations. Results are averaged over $36$ seeds and $\pm 1$ std error bars are displayed. Algorithm hyperparameters are discussed in Appendix~\ref{app:appendix-additional-experiments-implementation-details}.}
    \label{fig:ackley-longrun}
\end{figure}

Finally, to investigate the scalability of the algorithm, we consider a longer run of $10{,}000$ iterations on the Ackley function in dimension $d=10$, with $\eta=10^{-3}$
for the anchored Nystr\"om surrogate.
Figure~\ref{fig:ackley-longrun} shows the evolution of the mean simple regret, and
Table~\ref{tab:runtime-comparison} compares the runtimes of the three methods. The anchored Nystr\"om surrogate achieves the smallest
final mean simple regret while incurring virtually the same computational cost as the standard noiseless Nystr\"om surrogate.

\begin{remark}\label{rem:aprior-lengthscale-outputscale}
    To ensure fair comparison across the different modeling choices, the hyperparameters (kernel and kernel parameters) were fixed a priori by maximizing the marginal likelihood
    via GPyTorch with $10{,}000$ uniform random points in the domain. 
    Thus, we can focus solely on the comparison of the different surrogate construction methods.
\end{remark}

\begin{table}[htbp]
\footnotesize
\caption{Comparison of CPU runtime of $10{,}000$ iterations of BO on the Ackley function in $d=10$ on an Apple M5 Pro chip. Results are averaged over shared $36$ seeds.}\label{tab:runtime-comparison}
\begin{center}
  \begin{tabular}{lc}
        \toprule
        \textsc{Surrogate Method} & \textsc{time (s)} $\pm$ SD \\
        \midrule
        \textsc{Subset GP}   & $137.9 \pm 12.3$ \\
        \textsc{Nystr\"om GP} & $981.9 \pm 45.9$ \\
        \textsc{Anchored Nystr\"om GP}   & $982.7 \pm 60.6$ \\
        \bottomrule
    \end{tabular}
\end{center}
\end{table}

\subsection{Posterior approximation for a signal transduction cascade model}
\label{sec:posterior-approximation-numerical-experiments}
We consider the Bayesian inverse problem of inferring the kinetic parameters of a signal transduction cascade model studied in 
\cite{vyshemirsky2008bayesian,dondelinger2013ode,wang2014gaussian}. The model describes the interactions between two proteins, $S$ and $R$, where $S$ binds to $R$ to form a complex $RS$, leading to the activation of $R$ into its phosphorylated form $R_{pp}$. Let $S_d$ denote the 
degraded form of $S$. The temporal evolution of the concentrations $[S]$, $[S_d]$, $[R]$, $[RS]$, and $[R_{pp}]$ is governed by the following five-dimensional nonlinear ODE system:
\begin{align*}
    \frac{d[S]}{dt} 
    &= -k_1[S]-k_2[S][R]+k_3[RS],\\
    \frac{d[S_d]}{dt} 
    &= k_1[S],\\
    \frac{d[R]}{dt} 
    &= -k_2[S][R]+k_3[RS]
    +\frac{V[R_{pp}]}{K_m+[R_{pp}]},\\
    \frac{d[RS]}{dt} 
    &= k_2[S][R]-(k_3+k_4)[RS],\\
    \frac{d[R_{pp}]}{dt} 
    &= k_4[RS]-\frac{V[R_{pp}]}{K_m+[R_{pp}]}.
\end{align*}
Following \cite{wang2014gaussian}, we generate synthetic data by numerically solving the ODE system with true parameters $\boldsymbol{\theta}^*=(0.07,0.6,0.05,0.3,0.017,0.3)$ and initial 
state $(1,0,1,0,0)$. All five state variables are observed at 15 time points: $t = [0, 1, 2, 4, 5, 7, 10, 15, 20, 30, 40, 50, 60, 80, 100]$, with independent additive Gaussian noise of standard deviation $0.1$. We seek to infer the six unknown kinetic parameters $\boldsymbol{\theta}=(k_1,k_2,k_3,k_4,V,K_m)$, 
assigning independent Gamma priors with shape $4$ and scale $0.5$, truncated to the parameter domain
$
\mathcal{X} = [0.05,0.09] \times [0.4,0.8] \times [0.03,0.07]
\times [0.1,0.5] \times [0.015,0.019] \times [0.1,0.5],
$
following the ranges considered in \cite{wang2014gaussian}. Since each likelihood evaluation requires numerical integration of the ODE system, we aim to facilitate computationally efficient Bayesian inference by constructing accurate GP surrogates for the unnormalized log-posterior density.

We compare the posterior approximation accuracy of the
anchored Nystr\"om, standard noiseless Nystr\"om, and
subset GP surrogates using the EXPLOIT+ framework.
All three methods employ the SE kernel, with
hyperparameters estimated by maximizing the marginal
likelihood. Starting with $60$ uniformly sampled design
points, we sequentially acquire exploitation and
exploration points.
We set the inducing point budget to
$m_t=\min\{n_t,\lceil15\sqrt{t}\rceil\}$, where $n_t$
is the number of available design points at round $t$,
and allocate half of the inducing point budget to
random exploration.
We conduct $50$ independent experiments with a fixed
realization of the observed data and a budget of $4{,}000$
log-posterior evaluations per experiment, resulting in
a final inducing point budget of approximately $670$
($\approx 17\%$ of the total evaluation budget).
Posterior approximation accuracy is assessed in
Hellinger distance, numerically evaluated using
$32{,}768$ scrambled Sobol points.

\begin{figure}[htbp]
    \centering
    \includegraphics[height=0.3\textwidth]{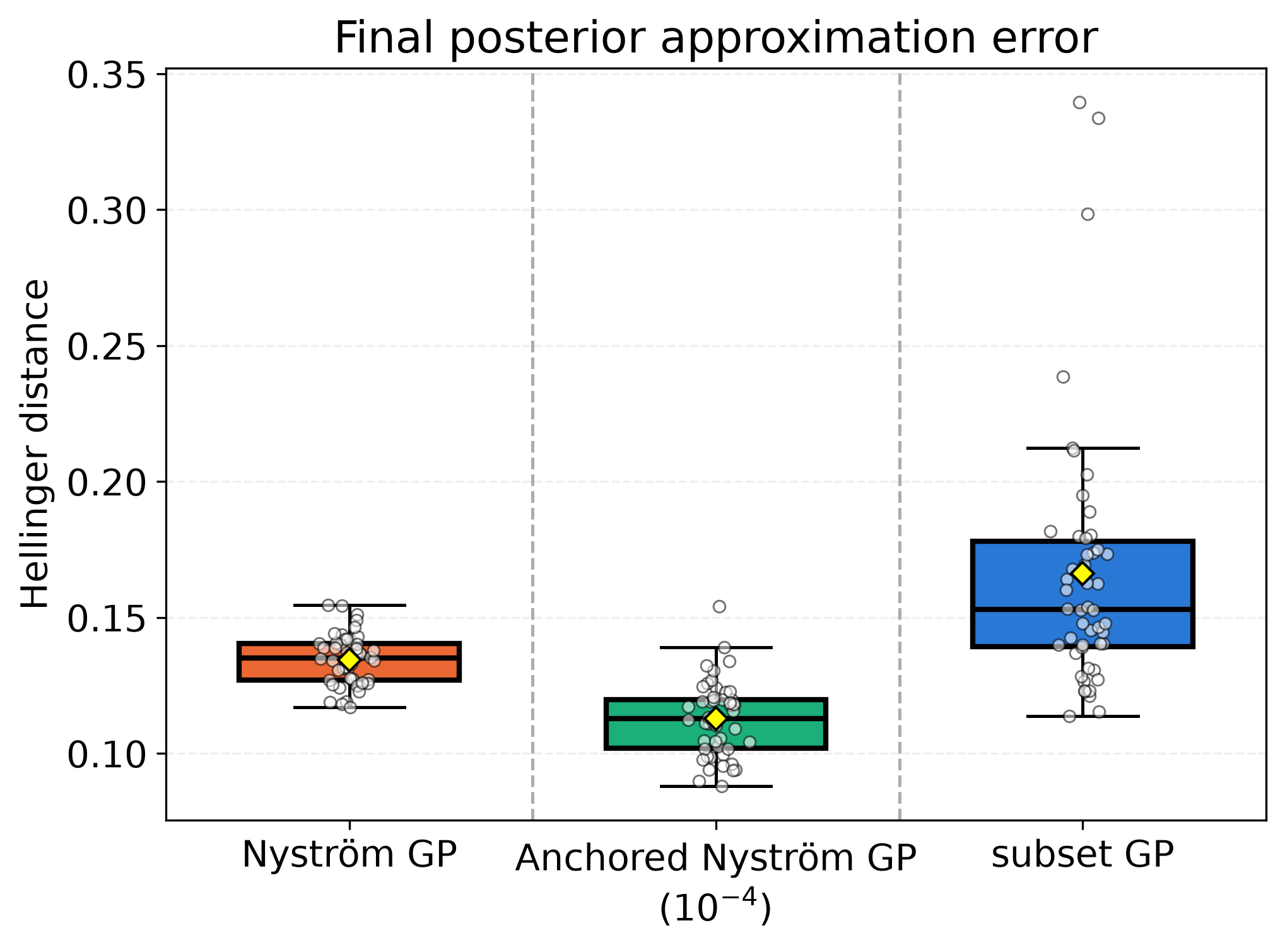}
    \includegraphics[height=0.3\textwidth]{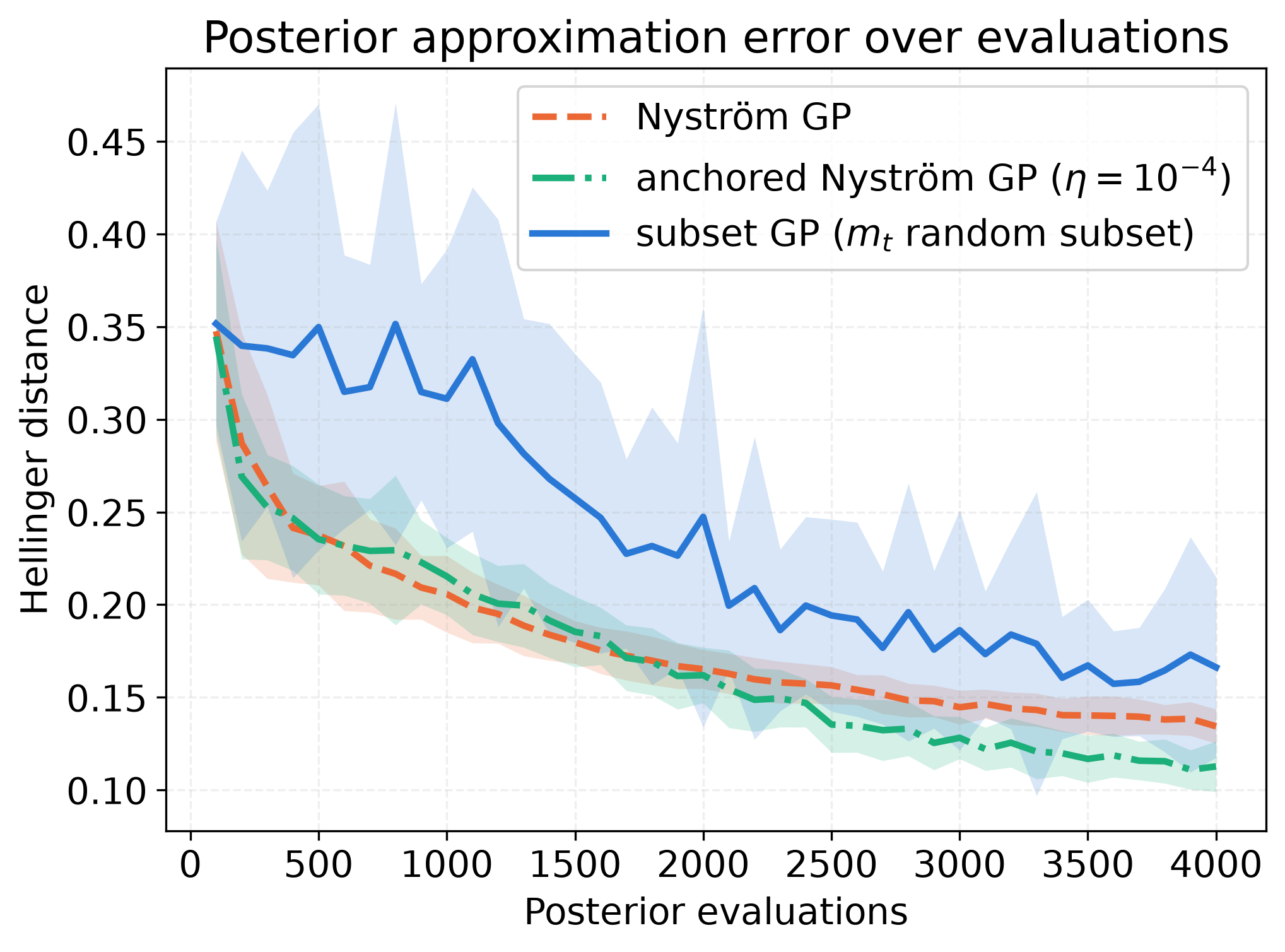}
    \caption{
    Posterior approximation errors for the signal 
    transduction cascade model over $50$ independent experiments. 
    Left: distribution of Hellinger distances after $4{,}000$ log-posterior 
    evaluations with an inducing point budget of approximately $670$. 
    Right: evolution of mean Hellinger distances as the number of 
    log-posterior evaluations increases. Shaded regions represent 
    one standard deviation across experiments.}
    \label{fig:hellinger_cascade}
\end{figure}

Figure~\ref{fig:hellinger_cascade} displays the
distribution of the final posterior approximation
errors (left) and the evolution of the mean
approximation errors with one standard deviation
bands as the evaluation budget increases (right). 
The anchored Nystr\"om surrogate with $\eta=10^{-4}$
achieves smaller mean Hellinger distances than both
competing methods
and exhibits substantially smaller variability than
the subset GP surrogate.
These results illustrate how anchoring can improve
posterior approximation accuracy without increasing
the dimension of the surrogate space.

\section{Discussion}
\label{sec:discussion}
This paper has introduced anchored Nystr\"om surrogates
for optimization and Bayesian inference in the noiseless
regime. The proposed construction incorporates all available function evaluations while retaining the computational advantages of low-dimensional kernel approximations and the approximation guarantees of kernel interpolation. Combined with random exploration, it yields convergence guarantees for Bayesian optimization and posterior approximation even when the dimension of the surrogate space grows sublinearly with the number of function evaluations. Our theoretical analysis establishes comparable approximation guarantees for anchored Nystr\"om and subset GP surrogates. 
Our numerical experiments illustrate that intermediate
values of the anchor parameter can improve upon both
limiting surrogate constructions in terms of approximation
accuracy, simple regret, and Hellinger distance.
The runtime comparisons indicate that anchoring incurs little additional computational cost relative to the standard noiseless Nystr\"om surrogate. Understanding under what conditions the additional function evaluations leveraged by the anchored surrogate lead to improved approximation accuracy remains an interesting question. 

Several directions for future research stem from this work. First, extending our methodology and theoretical analysis to noisy function evaluations, building on the recent developments in \cite{kim2026exploration}, would broaden its applicability to stochastic black-box optimization and Bayesian inference. Of particular interest is the development of computationally efficient surrogate-based Bayesian inference methods when noisy evaluations of the likelihood or unnormalized posterior density are available, as is often the case when likelihoods are estimated via Monte Carlo methods. Second, our reliance on the space-filling properties of random exploration motivates the investigation of alternative inducing point selection strategies, particularly in high-dimensional settings where the underlying function may exhibit additional structure. Finally, developing principled strategies for the joint selection of the anchor parameter, kernel hyperparameters, and dimension of the surrogate space is an important direction for future work.

\section*{Acknowledgments}
DSA was partly funded by NSF CAREER Award DMS-2237628. The authors used
OpenAI Codex and Claude to assist with proof auditing
and numerical code development. The authors assume responsibility for all
content.

\bibliographystyle{siamplain}
\bibliography{references}

\appendix

\section{Proofs}\label{app:proofs}
\begin{proof}[Proof of Proposition~\ref{prop:anchored-nystrom-surrogate-explicit}]
For any function $g:\mcX\to\R$, define 
$G_n = [g(x_1),\ldots,g(x_n)]^\top$ and 
$G_m = [g(u_1),\ldots,g(u_m)]^\top$, 
analogously to $F_n$ and $F_m$, which denote the evaluations 
of $f$ on $X_n$ and $U_m$, respectively.
    Note that any $g \in \mcH_{m}$ admits the form $g(\cdot) = k_{U_m}^\top (\cdot) \boldsymbol \alpha$ as introduced in Section~\ref{sec:anchored-nystrom-surrogate}. The reproducing property gives
    \begin{equation}\label{eq:appendix-minor-reproducing-results}
        G_n = K_{X_n, U_m} \boldsymbol \alpha, \quad
        G_m = K_{U_m, U_m} \boldsymbol \alpha, \quad
        \|g\|_{\mcH_k}^2 = \boldsymbol \alpha^\top K_{U_m, U_m} \boldsymbol \alpha.
    \end{equation}
    From \eqref{eq:subset-full-gp} and the RKHS norm identity above, we obtain
    \begin{align}
        \norm{G_m - F_m}_{K_{U_m, U_m}^{-1}}^2 &= (K_{U_m, U_m} \boldsymbol{\alpha} - F_m)^\top K_{U_m, U_m}^{-1}(K_{U_m, U_m} \boldsymbol{\alpha} - F_m) \nonumber \\
        &= (\boldsymbol{\alpha} - K_{U_m, U_m}^{-1}F_m)^\top K_{U_m, U_m}(\boldsymbol{\alpha} - K_{U_m, U_m}^{-1}F_m) \nonumber \\
        &= \norm{g - \mu_{n,\infty}}_{\mcH_k}^2.\label{eq:anchor-term-identity}
    \end{align}
This identity establishes the equivalence of the
objectives in \eqref{eq:anchored-nystrom-surrogate}
and \eqref{eq:anchored-nystrom-data-formulation}.
Substituting the representation of $g\in\mcH_m$
into \eqref{eq:anchored-nystrom-surrogate} and applying
\eqref{eq:anchor-term-identity} yields
    \begin{align*}
        J(\boldsymbol \alpha) 
        &= \frac{1}{n}
        \norm{K_{X_n, U_m} \boldsymbol \alpha - F_n}_2^2
        +
        \eta\norm{K_{U_m, U_m} \boldsymbol \alpha - F_m}_{K_{U_m, U_m}^{-1}}^2 \\
        &= \frac{1}{n}
        \norm{K_{X_n, U_m} \boldsymbol \alpha - F_n}_2^2
        +
        \eta(\boldsymbol\alpha^\top K_{U_m, U_m} \boldsymbol \alpha - 2 \boldsymbol \alpha^\top F_m + F_m^\top K_{U_m, U_m}^{-1} F_m).
    \end{align*}
    Setting $\nabla_{\boldsymbol \alpha} J = 0$, we get
    \begin{equation*}
        \frac{2}{n} K_{U_m, X_n}(K_{X_n, U_m} \boldsymbol\alpha - F_n) + 2\eta (K_{U_m, U_m} \boldsymbol\alpha - F_m) = 0.
    \end{equation*}
    Solving the $m \times m$ linear system
    \begin{equation*}
        \left( \frac{1}{n} K_{U_m, X_n} K_{X_n, U_m} + \eta K_{U_m, U_m} \right) \boldsymbol{\alpha} = \frac{1}{n}K_{U_m, X_n} F_n + \eta F_m ,
    \end{equation*}
    we get
    \begin{equation*}
        \widehat{\boldsymbol{\alpha}} = \left( \frac{1}{n} K_{U_m, X_n} K_{X_n, U_m} + \eta K_{U_m, U_m} \right)^{-1} \left( \frac{1}{n}K_{U_m, X_n} F_n + \eta F_m \right) .
    \end{equation*}
    Plugging back into the form of $g$,
    \begin{equation*}
        \mu_{n, \eta} (x) = k_{U_m}^\top(x) \left( \frac{1}{n} K_{U_m, X_n} K_{X_n, U_m} + \eta K_{U_m, U_m} \right)^{-1} \left( \frac{1}{n}K_{U_m, X_n} F_n + \eta F_m \right) .
    \end{equation*}
    Since $J$ is quadratic in $\boldsymbol{\alpha}$ with positive definite Hessian $\frac{2}{n} K_{U_m,X_n}K_{X_n,U_m} + 2\eta K_{U_m,U_m}$, it is strictly convex and coercive. Thus, the stationary point 
is the unique minimizer.
\end{proof}

\begin{proof}[Proof of Theorem~\ref{thm:anchored-nystrom-approximation}]
Recall from Section~\ref{sec:anchored-nystrom-surrogate} that, since $f\in\mcH_k$, the subset GP surrogate satisfies $\mu_{n,\infty}=P_m f$. We now prove the uniform approximation bound for $f-\mu_{n,\eta}$.

\begin{enumerate}
    \item \textbf{Step 1: Error decomposition.} Define
    \begin{equation*}
        D_1 \coloneqq f - P_m f, \quad 
        D_2 \coloneqq P_m f - \mu_{n,\eta}.
    \end{equation*}
    Note that $D_2 \in \mcH_m$ since both $P_m f$ and 
    $\mu_{n,\eta}$ belong to $\mcH_m$. By the triangle inequality,
    \begin{align}
        \norm{f - \mu_{n,\eta}}_{L^\infty(\mcX)}
        = \norm{D_1 + D_2}_{L^\infty(\mcX)} \le \norm{D_1}_{L^\infty(\mcX)} 
        + \norm{D_2}_{L^\infty(\mcX)}.
        \label{eq:base-inequality}
    \end{align}

    \item \textbf{Step 2: Bounding $D_1$.} 
    For each fixed $x \in \mcX$, using the reproducing property and self-adjointness of $P_m$, we have
    \begin{align*}
        |f(x) - (P_{m}f)(x)| = |\langle f, (I - P_{m}) k(\cdot,x) \rangle_{\mcH_k}| \le \norm{f}_{\mcH_k} \norm{(I-P_{m}) k(\cdot,x)}_{\mcH_k} \le B p_{U_m}(x).
    \end{align*}
    The first inequality follows from Cauchy--Schwarz in $\mcH_k$ 
and the second from the power function definition and the assumption 
on $f$. Taking the supremum over $x\in\mcX$ yields
    \begin{equation}
    \label{eq:anchored-random-power-error}
    \norm{D_1}_{L^\infty(\mcX)} = \norm{f-P_{m}f}_{L^\infty(\mcX)}
    \leq
    B\norm{p_{U_m}}_{L^\infty(\mcX)}.
    \end{equation}

    \item \textbf{Step 3: Bounding $D_2$.}
     Let $J$ denote the functional in 
    \eqref{eq:anchored-nystrom-projection-formulation}:
    \begin{equation*}
        J(g) = \frac{1}{n}
        \sum_{x\in X_n}|g(x)-f(x)|^2
        +
        \eta\norm{g - P_m f}_{\mcH_k}^2.
    \end{equation*}
    
    From Proposition~\ref{prop:anchored-nystrom-surrogate-explicit}, $J$ on $\mcH_m$ has a unique minimizer, namely $\mu_{n,\eta}$. Since $D_2\in\mcH_m$, the first-order optimality condition in the direction $D_2$ gives
    \begin{align*}
        0 = \frac{1}{2}\left.\frac{d}{ds}J(\mu_{n,\eta}+sD_2)\right|_{s=0}= -\frac{1}{n}\sum_{x\in X_n}(D_1(x)+D_2(x))D_2(x)
        -\eta\norm{D_2}_{\mcH_k}^2.
    \end{align*}
    Completing the square, we obtain
    \begin{align}
        \eta\norm{D_2}_{\mcH_k}^2
        = \frac{1}{n}\sum_{x\in X_n}
        \left(-D_1(x)D_2(x)-D_2(x)^2\right)
        \leq \frac{1}{4}\norm{D_1}_{L^\infty(\mcX)}^2.\label{eq:bdd_A5}
    \end{align}
    Thus, $\norm{D_2}_{\mcH_k}\leq \frac{1}{2\sqrt{\eta}}\norm{D_1}_{L^\infty(\mcX)}$. Furthermore, we can bound
    \begin{equation*}
        |D_2(x)| = | \langle D_2, k(\cdot,x) \rangle_{\mcH_k}| \le \norm{D_2}_{\mcH_k} \norm{k(\cdot,x)}_{\mcH_k} = \norm{D_2}_{\mcH_k} \sqrt{k(x,x)} \le \kappa \norm{D_2}_{\mcH_k}
    \end{equation*}
    via Cauchy-Schwarz and the definition of $\kappa$. Taking the supremum over $x \in \mcX$, $\norm{D_2}_{L^\infty (\mcX)} \le \kappa \norm{D_2}_{\mcH_k}$. Combining with \eqref{eq:bdd_A5}
    \begin{equation}\label{eq:anchored-minimizer-power-error}
        \norm{D_2}_{L^\infty(\mcX)}
        \leq \frac{\kappa}{2\sqrt{\eta}} \norm{D_1}_{L^\infty(\mcX)}.
    \end{equation}

    \item \textbf{Step 4: Conclusion.} Collecting the bounds from \eqref{eq:base-inequality}, \eqref{eq:anchored-random-power-error}, and \eqref{eq:anchored-minimizer-power-error}, we obtain
    \begin{align*}
        \norm{f-\mu_{n,\eta}}_{L^\infty(\mcX)}
        &\leq \left(1+\frac{\kappa}{2\sqrt{\eta}}\right)\norm{D_1}_{L^\infty(\mcX)}\\
        &= \left(1+\frac{\kappa}{2\sqrt{\eta}}\right)\norm{f-P_mf}_{L^\infty(\mcX)}\\
        &\leq B\left(1+\frac{\kappa}{2\sqrt{\eta}}\right)\norm{p_{U_m}}_{L^\infty(\mcX)}.
    \end{align*}
\end{enumerate}

\end{proof}

\begin{proof}[Proof of Theorem~\ref{thm:anchored-random-nystrom-rate}]
Let $W > 0$ be a constant width such that $\mcX$ can be contained in a translate of the box $[0,W]^d$, and let $q_{\min}>0$ be a lower bound on the density of $Q$. Let $\delta \in (0,1)$ be arbitrary. Let
$
    h_{U_t}
    \coloneqq
    \sup_{x\in\mcX}\min_{u\in U_t}\norm{x-u}_2
$
denote the fill distance of the inducing point set $U_t$ 
in $\mcX$. By the independence of the indices in $I_t^{\rm rand}$ from the exploration locations and the deterministic choice of $r_t$, the set $U_t^{\rm rand}$ consists of $r_t$ i.i.d. draws from $Q$. 
Since $U_t^{\rm rand} \subset U_t$, projection onto the larger space can only reduce the power function:
\begin{equation}
\label{eq:section-four-power-monotonicity}
p_{U_t}(x)
\leq
p_{U_t^{\rm rand}}(x),
\qquad x\in\mcX.
\end{equation}
In the following proof, $C>0$ denotes a constant independent of $t$, $T$, and $\delta$, which may be enlarged when needed.

\begin{enumerate}
    \item \textbf{Step 1: Local fill distance tail bound.} Standard covering estimates for domains satisfying an interior cone condition give the following inequality for some constants $C_0 > 0, C_1 > 0, \zeta_0 \in (0, W)$, where all of these constants depend only on dimension $d$, the cone parameters of $\mcX$, $W$, and $q_{\min}$ such that for every $t_0 < t \le T+1$ and every $0 < \zeta \le \zeta_0$  \cite[proof of Lemma~2]{oates2019convergence}:

    \begin{equation}
    \label{eq:fill-tail-restricted}
    \mathbb{P}(h_{U_t^{\rm rand}}>\zeta)
    \leq
    C_0\zeta^{-d}(1 - C_1 \zeta^d)^{r_t} \le C_0\zeta^{-d}\exp\bigl(-C_1 r_t\zeta^d \bigr),
    \end{equation}
    where we used the inequality $(1 - x)^{r_t} \le e^{-r_t x}$ for all $0 \le x \le 1$ ($C_1 \zeta_0^d \le 1$).

    \item \textbf{Step 2: Global fill distance tail bound.} We claim that for all $\zeta > 0$, 
    \begin{equation}
    \label{eq:fill-tail-full}
    \mathbb{P}(h_{U_t^{\rm rand}}>\zeta)
    \leq
    C'_0\zeta^{-d}\exp\bigl(-C'_1 r_t\zeta^d \bigr),
    \end{equation}
    where $C_0' \coloneqq C_0 (W \sqrt{d} /\zeta_0)^d,~ C'_1 \coloneqq C_1(\zeta_0/(W \sqrt{d}))^d.$
    For $0 < \zeta \le \zeta_0$, notice \eqref{eq:fill-tail-full} is weaker than \eqref{eq:fill-tail-restricted} since $C_0'\geq C_0$ and $C_1'\leq C_1$. For $\zeta_0 < \zeta \le W \sqrt{d}$, \eqref{eq:fill-tail-restricted} at $\zeta_0$ gives
    \begin{equation*}
    \mathbb{P}(h_{U_t^{\rm rand}}>\zeta) \le \mathbb{P}(h_{U_t^{\rm rand}}>\zeta_0) \leq C_0\zeta_0^{-d}\exp\bigl(-C_1 r_t\zeta_0^d \bigr).
    \end{equation*}
    Using identities $C_0 \zeta_0^{-d} = C_0' (W \sqrt{d} )^{-d}$ and $C_1 \zeta_0^d = C_1' (W \sqrt{d})^d$ with $\zeta \le W \sqrt{d}$, we have 
    \begin{equation*}
    \mathbb{P}(h_{U_t^{\rm rand}}>\zeta) \le C_0' (W \sqrt{d})^{-d} \exp\bigl(-C_1' r_t (W \sqrt{d})^d \bigr) \le C_0' \zeta^{-d} \exp\bigl(-C_1' r_t \zeta^d \bigr).
    \end{equation*}
    Finally, for $\zeta > W \sqrt{d}$, the left hand side is zero as $W \sqrt{d} \ge \operatorname{diam}(\mcX)$, and hence the inequality is trivially true. Hence, we have an unrestricted fill distance tail bound.

    \item \textbf{Step 3: Choice of fill distance threshold.} To later allow for a union bound to be taken over all $t_0 < t \le T+1$, we set $L \coloneqq \log(eT/\delta)$. Since $T > 1$, and $\delta<1$, note that $L \ge 1$. Choose $C>0$ sufficiently large such that $C_0'/C^d\le 1$ 
and $C_2\coloneqq C_1'C^d\ge 2$. Let 
$\zeta_t\coloneqq C(L/r_t)^{1/d}$, so that 
$r_t\zeta_t^d=C^dL$. Then, by 
\eqref{eq:fill-tail-full}
\begin{align*}
    \mathbb{P}(h_{U_t^{\rm rand}}>\zeta_t)
    \le \frac{C_0'r_t}{C^d L}
    \exp(-C_1'C^d L)\le T\left(\frac{\delta}{eT}\right)^{C_2}\le T\left(\frac{\delta}{eT}\right)^2
    \le \frac{\delta}{T},
\end{align*}
where the last two inequalities follow from $C_2\ge 2$ 
and $\delta\in(0,1)$. Note that $C$ is independent of $t$, $T$, and $\delta$, and further note that $C$ only depends on the domain, dimension, and $q_{\min}$.

    \item \textbf{Step 4: All time bound.} Let $A_t \coloneqq \{h_{U_t^{\rm rand}} > \zeta_t\}$. By a union bound over $A_t$,
    \begin{equation*}
        \mathbb{P}(\bigcup_{t=t_0+1}^{T+1} A_t) 
        \le \sum_{t=t_0+1}^{T+1} \mathbb{P}( A_t )
        \le (T-t_0 + 1) \cdot \frac{\delta}{T} 
        \le \delta.
    \end{equation*}
    Hence the event $\mcE \coloneqq \bigcap_{t=t_0 + 1}^{T+1} A_t^c$ has probability $\mathbb{P}(\mcE) \ge 1 - \delta$, and on $\mcE$, $h_{U_t^{\rm rand}} \le \zeta_t$ for all $t_0 < t \le T+1$.

    \item \textbf{Step 5: Bounding the fill distance.} Substituting the definition of $\zeta_t$ gives, with probability at least $1-\delta$, simultaneously for all $t_0 < t \leq T + 1$,
    \begin{equation}
    \label{eq:fill-final}
    h_{U_t^{\rm rand}}
    \leq
    C\left(\frac{\log(eT/\delta)}{r_t}\right)^{1/d}.
    \end{equation}
For $t_0<t\leq T+1$ such that
$C\left(\log(eT/\delta)/r_t\right)^{1/d}\leq h_0$, by
Assumption~\ref{ass:power-function-decay}, with $\psi_k$ increasing, $\|p_{U_t^{\rm rand}}\|_{L^\infty(\mcX)}\leq C_k\psi_k(h_{U_t^{\rm rand}})$ on $\mcE$. Combining with \eqref{eq:section-four-power-monotonicity} and \eqref{eq:fill-final},
\begin{equation}\label{Ineq:THM3_1}
\|p_{U_t}\|_{L^\infty(\mcX)}
\leq
\|p_{U_t^{\rm rand}}\|_{L^\infty(\mcX)}
\leq
C_k\,\psi_k\left(
C\left(
\frac{\log(eT/\delta)}{r_t}
\right)^{1/d}
\right).
\end{equation}
\item \textbf{Step 6: Conclusion.}
Recall that Theorem~\ref{thm:anchored-nystrom-approximation} gives the deterministic estimate
\begin{equation}\label{Ineq:THM3_2}
\norm{f - \mu_{t-1, \eta}}_{L^\infty(\mcX)}
\leq
B \Bigl(1+\frac{\kappa}{2\sqrt{\eta}}\Bigr)\|p_{U_t}\|_{L^\infty(\mcX)} .
\end{equation}
Combining \eqref{Ineq:THM3_1} and \eqref{Ineq:THM3_2}, we obtain, 
on the event $\mcE$ with probability at least $1-\delta$,
\begin{equation*}
    \norm{f-\mu_{t-1,\eta}}_{L^\infty(\mcX)}
    \leq
    B\left(1+\frac{\kappa}{2\sqrt{\eta}}\right)C_k
    \psi_k\left(
        C\left(\frac{\log(eT/\delta)}{r_t}\right)^{1/d}
    \right)
\end{equation*}
simultaneously for all $t_0<t\leq T+1$ satisfying
$C(\log(eT/\delta)/r_t)^{1/d}\leq h_0$.
\end{enumerate}

Under \eqref{eq:inducing-point-growth}, there exists a constant 
$c_r>0$ such that $r_t\geq c_r t^\alpha$ for all $t>t_0$.
For fixed $\eta>0$, by the monotonicity of $\psi_k$ and 
enlarging $C$, 
we obtain the simplified bound 
in \eqref{eq:anchored-random-nystrom-rate-simplified} 
on the same event $\mcE$:
\begin{equation*}
    \norm{f-\mu_{t-1,\eta}}_{L^\infty(\mcX)}
    \leq
    C\psi_k\left(
        C\left(\frac{\log(eT/\delta)}{t^\alpha}\right)^{1/d}
    \right)
\end{equation*}
for all $t_0<t\leq T+1$ satisfying 
$C(\log(eT/\delta)/t^\alpha)^{1/d}\leq h_0$.
\end{proof}

\begin{proof}[Proof of Proposition~\ref{prop:stability-surrogate-posterior-measures}]
    First, let $Z_\pi$ and $Z_{\pi_\mu}$ denote the normalizing constants of $\pi$ and $\pi_\mu$, respectively. It is immediate that $\pi$ is a normalizable probability density as $Z_\pi$ is positive and finite by assumption. From the finiteness of $\varepsilon$,
    \begin{equation*}
        Z_{\pi_\mu} = \int_\mcX \exp(\mu(x) - f(x)) \exp(f(x))\,dx \implies Z_{\pi_\mu} \in [e^{-\varepsilon}Z_\pi, e^{\varepsilon}Z_\pi] .
    \end{equation*}
    Hence, $\pi_\mu$ is a normalizable probability density as well. Further, we can define
    \begin{equation}
        Z_{1/2} \coloneqq \int_\mcX \exp\left( \frac{\mu(x) + f(x)}{2} \right)\,dx, \quad 
        \pi_{1/2}(x) \coloneqq \frac{1}{Z_{1/2}} \exp\left( \frac{\mu(x) + f(x)}{2} \right), 
    \end{equation}
    since, by a similar argument,
    \begin{equation*}
        Z_{1/2} = \int_\mcX \exp\left( \frac{\mu(x) - f(x)}{2} \right) \exp\left( f(x) \right)\,dx \implies Z_{1/2} \in [e^{-\varepsilon/2} Z_\pi, e^{\varepsilon/2} Z_\pi] .
    \end{equation*}
    
    \begin{enumerate}
        \item \textbf{Step 1: Rewriting the Hellinger distance.} 
        \begin{equation}
            d_H^2(\pi, \pi_\mu) 
            = \frac{1}{2} \int_\mcX \left( \sqrt{\pi(x)} - \sqrt{\pi_\mu(x)} \right)^2\,dx 
            = 1 - \int_\mcX \sqrt{\pi(x) \pi_\mu(x)}\,dx 
            = 1 - \frac{Z_{1/2}}{\sqrt{Z_\pi Z_{\pi_\mu}}} .
        \end{equation}
        Let $\E_{\pi_{1/2}}$ denote expectation with respect to 
        $X\sim\pi_{1/2}$. From
        \begin{align}
            Z_\pi 
            &= \int_\mcX \frac{1}{Z_{1/2}}\exp\left( \frac{f(x) + \mu(x)}{2} \right) \exp\left( \frac{f(x) - \mu(x)}{2} \right) Z_{1/2}\,dx \notag \\
            &= Z_{1/2} \E_{ \pi_{1/2}}\left[ \exp\left( \frac{f(X) - \mu(X)}{2} \right)\right] , \\
            Z_{\pi_\mu}
            &= \int_\mcX \frac{1}{Z_{1/2}}\exp\left( \frac{\mu(x) + f(x)}{2} \right) \exp\left( \frac{\mu(x) - f(x)}{2} \right) Z_{1/2}\,dx \notag \\
            &= Z_{1/2} \E_{ \pi_{1/2}}\left[ \exp\left( \frac{\mu(X) - f(X)}{2} \right)\right] ,
        \end{align}
        we can rewrite
        \begin{equation}\label{eq:hellinger-intermediate-term}
            \frac{Z_{1/2}}{\sqrt{Z_\pi Z_{\pi_\mu}}} 
            = \left( \E_{ \pi_{1/2}}\left[ \exp\left( \frac{f(X) - \mu(X)}{2} \right)\right] \E_{ \pi_{1/2}}\left[ \exp\left( \frac{\mu(X) - f(X)}{2} \right)\right] \right)^{-1/2} .
        \end{equation}

        \item \textbf{Step 2: Apply Hoeffding's lemma.} With $X \sim \pi_{1/2}$, define $Y = \frac{f(X) - \mu(X)}{2} \in [ -\varepsilon/2, \varepsilon/2]$. By Hoeffding's lemma for bounded random variables \cite[Lemma~2.2]{massart2013concentrationinequalities}, for all $\lambda \in \R$,
\begin{equation}\label{eq:hoeffding-bound}
            \E_Y \left[ \exp(\lambda (Y - \E[Y])) \right] 
            \leq \exp\left(\frac{\lambda^2 \varepsilon^2}{8}\right) .
        \end{equation}
        Then, applying \eqref{eq:hoeffding-bound} to \eqref{eq:hellinger-intermediate-term},
        \begin{equation}
            \frac{Z_{1/2}}{\sqrt{Z_\pi Z_{\pi_\mu}}} 
            = \left( \E_{Y}\left[ \exp(Y - \E[Y])\right] \E_{Y}\left[ \exp(-(Y - \E[Y])) \right] \right)^{-1/2} 
            \ge \exp\left(\frac{ - \varepsilon^2}{8}\right).
        \end{equation}

        \item \textbf{Step 3: Conclusion.} Combining steps 1 and 2,
        \begin{equation}
            d_H^2(\pi, \pi_\mu) 
            = 1 - \frac{Z_{1/2}}{\sqrt{Z_\pi Z_{\pi_\mu}}} 
            \le 1 - \exp\left(\frac{ - \varepsilon^2}{8}\right)
            \le \frac{\varepsilon^2}{8} ,
        \end{equation}
        where we use the fact that $1 - e^{-x} \le x,\ \forall x \in \R$ for the last inequality. Taking square roots on both sides of the final inequality gives the desired result. 
    \end{enumerate}
\end{proof}

\section{Additional experiments and implementation details}
\label{app:appendix-additional-experiments-implementation-details}

This appendix provides further implementation details
and additional numerical experiments complementing
Section~\ref{sec:numerical-experiments}.
Throughout our experiments, we add a jitter term
$\tau I_m$ to the matrices to be inverted for numerical
stability, where $I_m$ is the $m$-dimensional identity
matrix and $\tau>0$ is a small constant.
The three surrogates are thus implemented as follows:

\begin{itemize}
    \item Subset GP surrogate:
    \[
        \mu_{n,\infty}
        =
        k_{U_m}^\top(\cdot)
        \left(K_{U_m,U_m}+\tau I_m\right)^{-1}F_m.
    \]

    \item Standard noiseless Nystr\"om surrogate:
    \[
        \mu_{n,0}
        =
        k_{U_m}^\top(\cdot)
        \left(
            \frac{1}{n}K_{U_m,X_n}K_{X_n,U_m}
            +\tau I_m
        \right)^{-1}
        \frac{1}{n}K_{U_m,X_n}F_n.
    \]

    \item Anchored Nystr\"om surrogate:
    \[
        \mu_{n,\eta}
        =
        k_{U_m}^\top(\cdot)
        \left(
            \frac{1}{n}K_{U_m,X_n}K_{X_n,U_m}
            +\eta K_{U_m,U_m}
            +\tau I_m
        \right)^{-1}
        \left(
            \frac{1}{n}K_{U_m,X_n}F_n+\eta F_m
        \right).
    \]
\end{itemize}
Additionally, prior to surrogate construction, the observed 
function values (e.g. in $F_n$ and $F_m$) are centered by subtracting the empirical mean of all $n$ datapoints, which is subsequently added back to the 
resulting surrogate. This centering procedure is employed 
to better accommodate the zero-mean GP prior.

\subsection{Univariate test functions}
For the univariate test functions, we use a jitter
level of $\tau=10^{-12}$ throughout.
The functional forms and domains of the two target
functions are given below:

\begin{itemize}
    \item Gramacy \& Lee (2012):
    \[
        f(x)=\frac{\sin(10\pi x)}{2x}+(x-1)^4,
        \qquad x\in[0.5,2.5].
    \]

    \item Modified Higdon:
    \[
        f(x)=
        \begin{cases}
            \sin(\pi x/5)+0.2\cos(4\pi x/5),
            & x<10,\\
            x/10-1, & x\geq10,
        \end{cases}
        \qquad x\in[0,20].
    \]
\end{itemize}

\subsection{Bayesian optimization}
For all three benchmark functions, we denote
$x=(x^1,\ldots,x^d)$ and use a jitter level of
$\tau=10^{-8}$ throughout.
The functional forms and domains of the BO target
functions are presented below (the standard formulations
are negated to remain in the maximization setting):
\begin{itemize}
    \item Ackley function:
    \begin{align*}
        f(x) =
        20\exp\left(-\frac{1}{5}
        \sqrt{\frac{1}{d}\sum_{i=1}^{d}(x^i)^2}\right)
        + \exp\left(\frac{1}{d}\sum_{i=1}^{d}\cos(2\pi x^i)\right)
        - 20 - \exp(1), \\
        \quad x\in[-32.768,32.768]^d.
    \end{align*}

    \item Rastrigin function:
    \begin{equation*}
        f(x) = - 10d - \sum_{i=1}^{d}
        \left[(x^i)^2-10\cos(2\pi x^i)\right],
        \quad x\in[-5.12,5.12]^d.
    \end{equation*}

    \item Levy function: With $\omega_i = 1 + \frac{x^i-1}{4}$,
    for all $i\in\{1,\ldots,d\}$
    \begin{align*}
        f(x) =
        - \{ \sin^2(\pi\omega_1)
        + \sum_{i=1}^{d-1}(\omega_i-1)^2
        \left[1+10\sin^2(\pi\omega_i+1)\right] \\
        + (\omega_d-1)^2
        \left[1+\sin^2(2\pi\omega_d)\right] \},
        \quad x\in[-10,10]^d.
    \end{align*}
\end{itemize}

For all experiments regarding BO, the following rate schedules were used for $m_t$ and $r_t$ with fixed $\rho = 1.0, \alpha=0.5, \gamma=0.5$ throughout.
\[
m_t = \lceil \rho t^\alpha \rceil, \quad r_t = \left\lfloor \gamma m_t \right\rfloor .
\]
For acquisition function optimization, we used multi-start quasi-Newton method with the top 10 candidates.

\begin{figure}[htbp]
    \centering
    \includegraphics[width=0.9\textwidth]{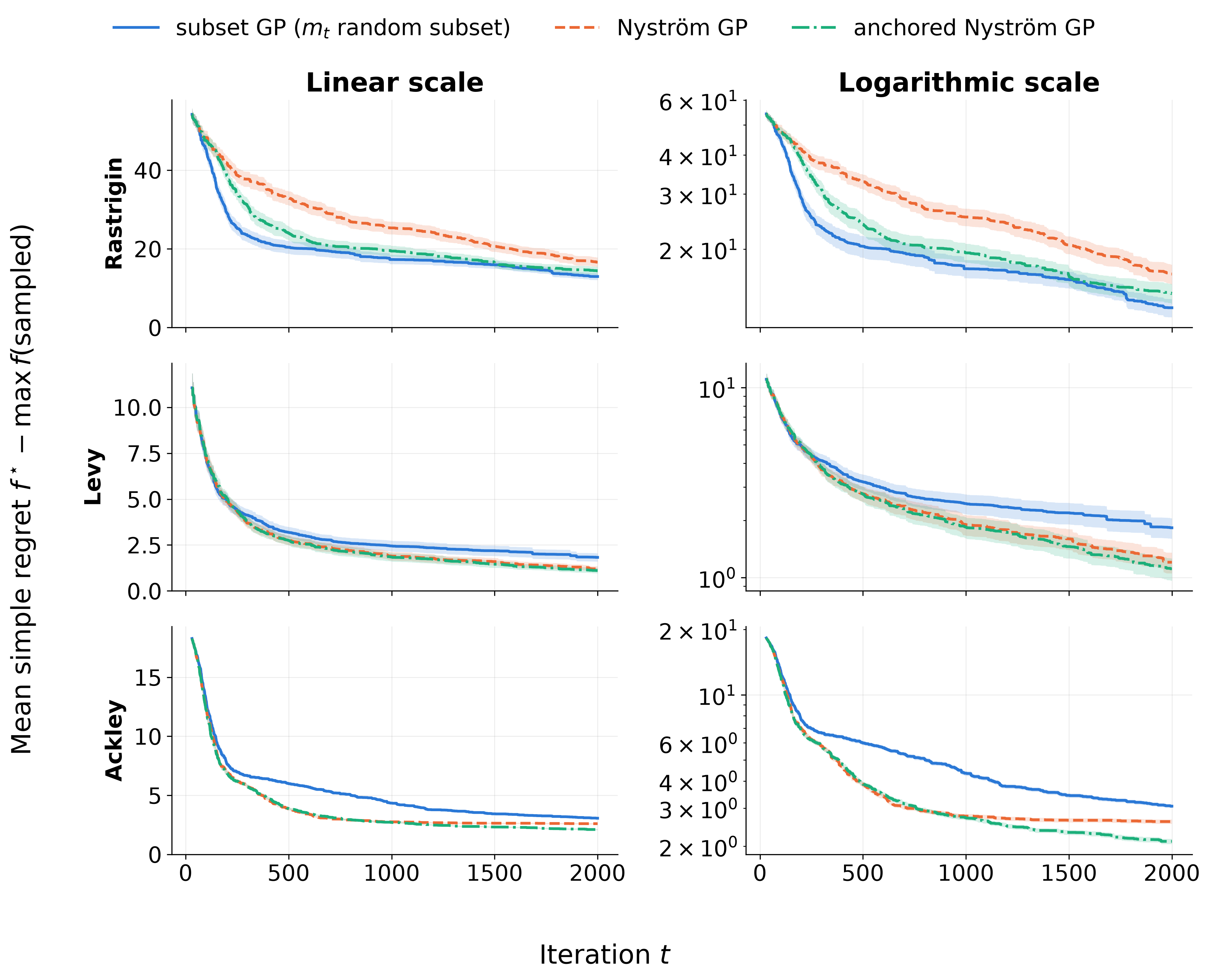}
    \caption{Evolution of mean simple regrets for Ackley, Levy, and Rastrigin. Anchored Nystr\"om GP uses $\eta=10^{-3}$. Results are averaged over $36$ shared seeds with $\pm 1$ std error bars of the mean displayed.}
    \label{fig:ackley-levy-rastrigin-anchored}
\end{figure}

To compare the evolution of simple regret over $t$,
Figure~\ref{fig:ackley-levy-rastrigin-anchored} plots
the mean simple regret for each test function with
$\eta=10^{-3}$ for the anchored Nystr\"om surrogate,
a value of $\eta$ that achieves final mean simple
regret comparable to or smaller than that of the
better of the two limiting surrogates.

\subsection{Posterior approximation} 
\begin{figure}[htbp]
    \centering
    \includegraphics[width=0.95\textwidth]{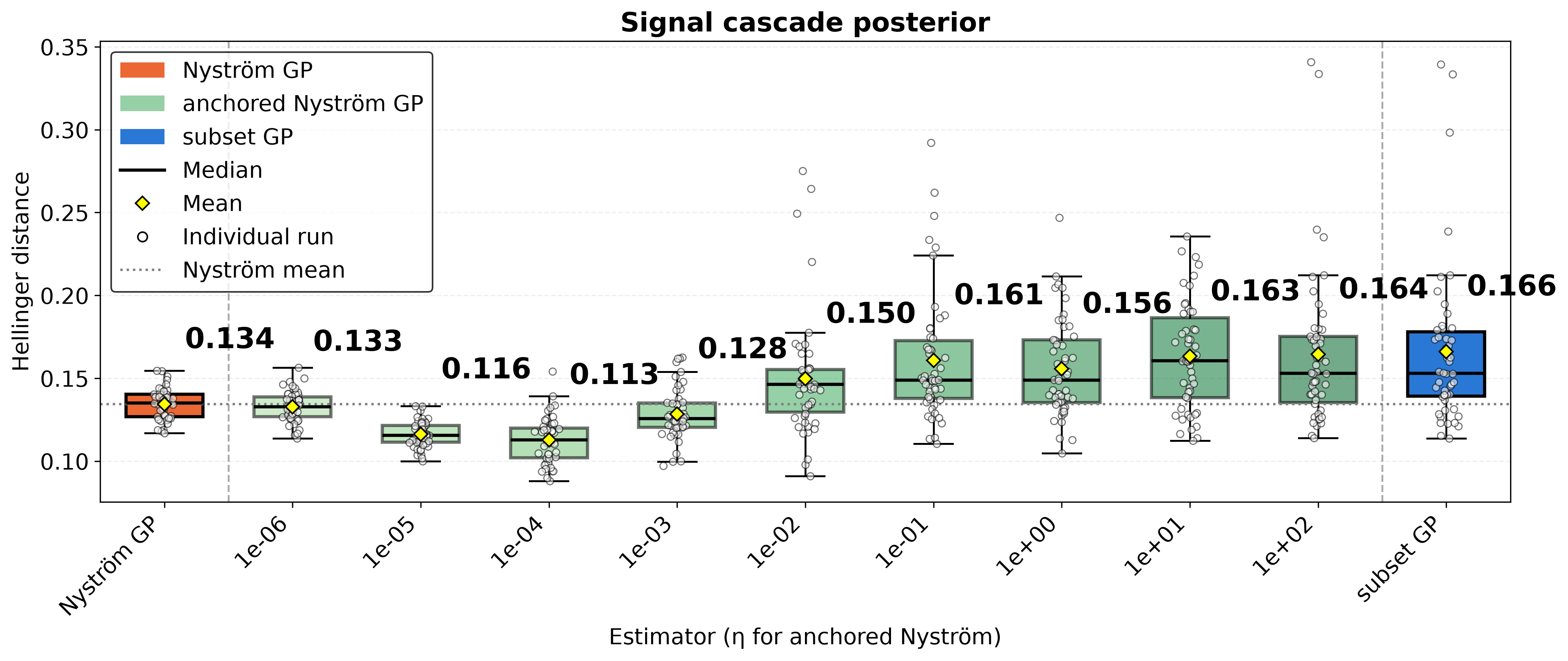}
    \caption{Comparison of different surrogate choices for posterior approximation in terms of Hellinger distance, with a range of $\eta = 10^{-6}, 10^{-5}, \ldots, 10^{2}$ for the anchored Nystr\"om GP surrogate. Black numbers next to each boxplot denote the mean.}
    \label{fig:hellinger-boxplot}
\end{figure}

For posterior approximation, we use a jitter level of $\tau=10^{-8}$ throughout. As the goal of this section is to approximate the posterior, we used computationally efficient grid-based acquisition function optimization over a fixed set of $2048$ points from $\mcX$
\cite{kim2025bayesianoptimizationinexactacquisition}. Furthermore, we also present the sensitivity plot for $\eta$ in Figure~\ref{fig:hellinger-boxplot}. As shown, anchored Nystr\"om achieves the smallest mean Hellinger distance with $\eta = 10^{-4}$. Additionally, anchoring can be clearly seen to provide a continuum between the two limiting surrogates, smoothly interpolating between the Nystr\"om GP and subset GP performances, while achieving better mean performance than both.

\end{document}